\documentclass[11pt,a4paper]{article}
\usepackage[T1]{fontenc}
\usepackage[utf8]{inputenc}
\usepackage{lmodern}
\usepackage[margin=2cm]{geometry}
\usepackage{amsmath,amssymb,amsfonts,bm}
\usepackage{graphicx}
\usepackage{booktabs,tabularx,array,multirow}
\usepackage{xcolor}
\usepackage{caption}
\usepackage{pifont}
\usepackage{newfloat,algpseudocode}
\DeclareFloatingEnvironment[name=Algorithm,placement=htbp]{algofloat}
\usepackage{authblk}
\usepackage{adjustbox}
\usepackage{etoolbox}
\AtBeginEnvironment{table}{\footnotesize\setlength{\tabcolsep}{4pt}}
\usepackage[numbers,sort&compress,square]{natbib}
\usepackage{xurl}
\usepackage[hidelinks]{hyperref}

\title{Complementary Multi-Scale 3D/2D Cerebral Vessel Registration with Agreement-Based Failure Detection}
\author[1,3]{Sheng Cao}
\author[1,2,*]{Shuxiang Guo}
\author[3]{Jian Guo}
\author[2]{Chunying Li}
\author[4]{Bin Wang}
\author[4]{Mingchao Ding}
\affil[1]{School of Life Science and Key Laboratory of Convergence Medical Engineering System and Healthcare Technology, Ministry of Industry and Information Technology, Beijing Institute of Technology, Beijing 100081, China}
\affil[2]{Department of Electronic and Electrical Engineering and Advanced Institute for Ocean Research, Southern University of Science and Technology, Shenzhen 518055, China}
\affil[3]{Shenzhen Institute of Advanced Biomedical Robot Co., Ltd., Shenzhen 518000, China}
\affil[4]{Aerospace Center Hospital, Beijing, China}
\affil[*]{Corresponding author: \href{mailto:guo.shuxiang@sustech.edu.cn}{guo.shuxiang@sustech.edu.cn}}
\date{}

\begin{document}
\maketitle

\begin{abstract}
During endovascular interventions, planned paths can be projected onto live angiograms by registering a 3D cerebral vessel model to 2D images. In a single view, a plausible but incorrect alignment can be obscured by vessel overlap. Reliable path guidance therefore requires both accurate registration and detection of failures without an intraoperative gold standard. Two coarse registration strategies were used to generate candidate poses at four initial kernel widths. Bidirectional matching was used in symmetric Gaussian kernel registration (GK-sym), whereas one-way matching was guided by local vessel patterns in shape-context-guided registration (SC-GK-sym). All candidates were refined with the same symmetric objective. The pose with the highest bidirectional centerline overlap was selected and accepted only if the mean 3D distance between corresponding model points at the two methods' best poses was below 2~mm. Angiograms from 10 patients were used in 3850 trials under 12 conditions defined by view, initial displacement and model completeness. With eight registrations per trial, the mean success rate across conditions was 91.5\% for the combination, 84.5\% for GK-sym ($p=0.002$) and 88.9\% for SC-GK-sym ($p=0.006$). Overall, 94.8\% of failures were flagged. The acceptance rate was 72.1\%, and 99.2\% of accepted poses were correct.

\end{abstract}

\section{Introduction}

Endovascular treatment of cerebral aneurysms, arteriovenous malformations and ischemic stroke is guided by live 2D digital subtraction angiography (DSA). Vessel depth and connectivity can be assessed on a 3D rotational angiogram (3D-DSA) acquired before or at the start of the procedure. To overlay this anatomy on live images, the 3D model must be registered to the current C-arm geometry \cite{markelj2012review,unberath2021ml,denton2024tracking}. A rigid transformation is generally sufficient for cerebral vessels because of the constraints imposed by the skull. For guidance, registration errors should be kept below approximately 2~mm across a range of initial displacements and with one or two views \cite{mitrovic2013mgp}. Limited robustness in a single view was documented in a comparison of ten methods on angiograms from 25 patients \cite{mitrovic2018evaluation}.

\begin{figure}[!htbp]
\centering
\includegraphics[width=\textwidth]{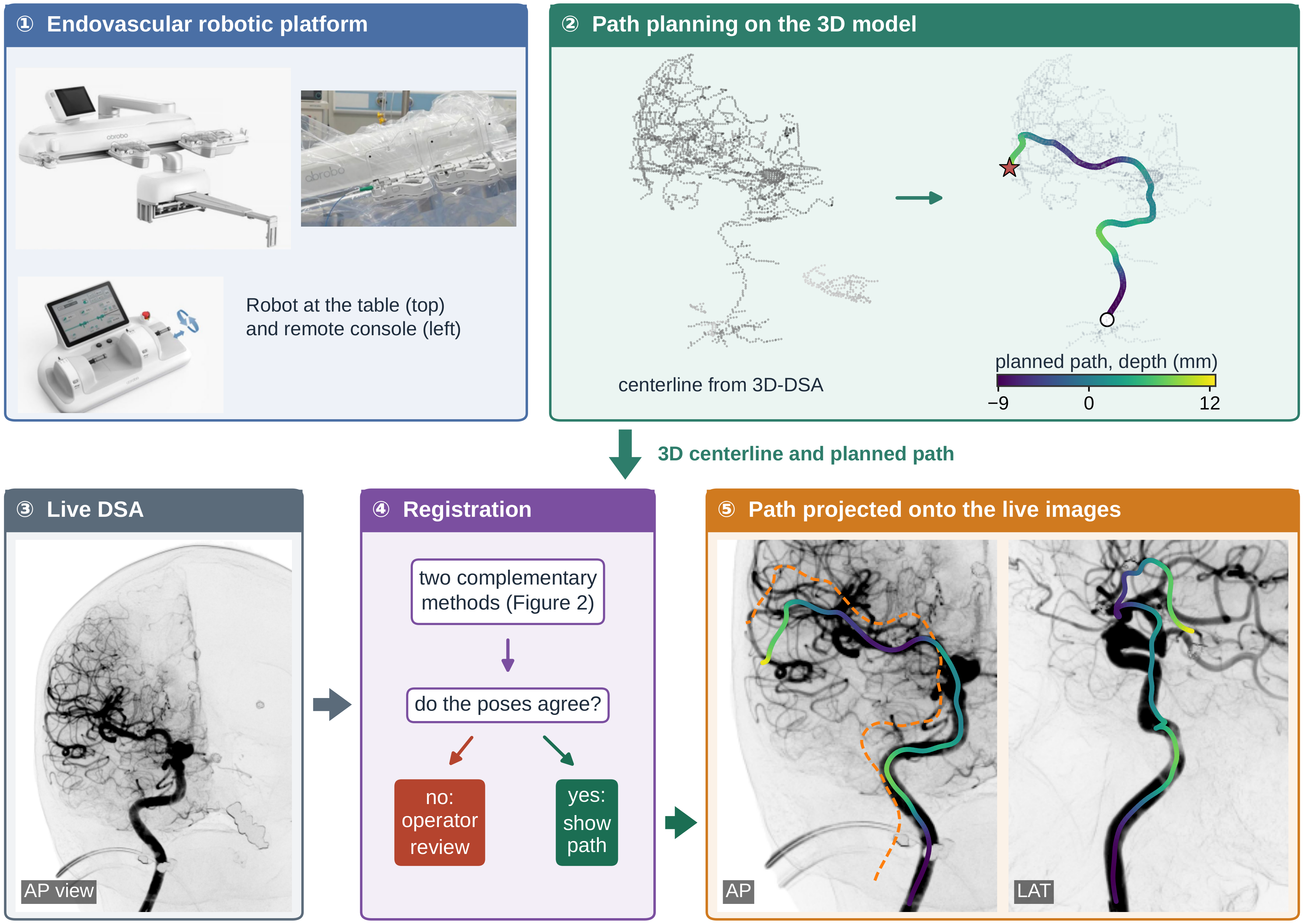}
\caption{Intended use of the registration, illustrated on Dataset 4 of \cite{mitrovic2013mgp}. \ding{172} Teleoperated vascular interventional robot. \ding{173} A path is planned on the 3D vessel centerline extracted from 3D-DSA. \ding{174} Live DSA. \ding{175} The model is registered with two methods, and the path is shown only if agreement between their poses is established. \ding{176} The planned path projected onto the live images (dashed: initial pose; colored by depth: after registration of both views with the proposed scheme).\label{fig:pipeline}}
\end{figure}

In robot-assisted vascular intervention, a path can be planned on a 3D vessel tree and projected onto the live image for guidance (Figure~\ref{fig:pipeline}). At a projected crossing, the intended branch can be distinguished from a vessel at a different depth on the 3D model. If the model is misregistered, however, the path may be displayed over the wrong branch. As image-guided functions are incorporated into teleoperated systems \cite{pescio2025endorobotics,yao2026embodied}, reliable overlays are needed alongside instrument delivery, sensing and path planning \cite{cao2024reciprocating,lyu2024force,li2025multimodal,yan2025catheter,cao2024elastic}. Path planning has been combined with 3D visual navigation \cite{fu2025pathplanning}, image fusion \cite{guan2023fusion} and fast 3D/2D vessel registration \cite{song2024ipnp,song2025vascularpilot,yao2025guidewire}. For an individual overlay, the reliability of the estimated pose must also be assessed.

In feature-based registration, the 3D vessel centerline is aligned with 2D centerlines extracted from the angiograms. In iterative closest point (ICP) registration \cite{besl1992icp}, nearest-neighbor matching and pose updates are alternated. In kernel correlation \cite{tsin2004kernel} and Gaussian mixture formulations \cite{jian2011gmm,myronenko2010cpd}, hard correspondences are replaced by smooth robust kernels that are annealed from coarse to fine. In a single projection, overlapping or parallel cerebral vessels are common. A projected point is therefore often closer to a neighboring vessel than to its true counterpart, and an incorrect but locally consistent pose may be obtained. One remedy is a symmetric cost, under which every 2D point must also be accounted for by the model. Another is to compare the pattern of the surrounding vessels. The shape context \cite{belongie2002shape}, a log-polar histogram of the neighborhood of a point, has been used to match vessel bifurcations in 2D/3D angiography \cite{groher2007bvm}, to prune correspondences in anatomy-based 3D/2D registration \cite{zheng2006correspondence} and to initialize the membership probabilities of a mixture model in 2D non-rigid point-set registration \cite{ma2016prgls}; local orientation has likewise been added to Gaussian mixtures for coronary registration \cite{baka2014ogmm}.

A trade-off arises when the model is incomplete. With a symmetric cost, contraction of the projection onto a dense cluster of vessels is penalized. If an entire region is missing from the model, a penalty is also incurred for visible vessels with no valid model counterpart. Local vessel patterns can instead be used to guide coarse matching, but anatomical neighborhoods may be ambiguous under large initial displacements. The preferred matching strategy may therefore depend on model coverage and the magnitude of the initial displacement.

Without a gold standard, a failed registration has to be recognized from the images or from the registration results themselves. In a comparison of four methods for rigid registration of pelvic CT images by Wu and Murphy \cite{wu2010precision}, variation across methods was identified as a useful estimate of uncertainty. In registration networks, the quality of rigid registrations is estimated from several mutually registered images \cite{datteri2012networks}. For 3D/2D registration, misalignment has been detected with a similarity measure based on learned prior knowledge \cite{mitrovic2014misalignment} and with a pre-trained neural network \cite{schaffert2020misalignment}.

A high overlap score can be obtained even when the wrong branches are aligned. Two decisions are therefore distinguished here. The best-fitting pose is selected by a common objective, and its suitability for display is assessed from the agreement between estimates obtained with different coarse matching constraints. Three components are evaluated.

\begin{enumerate}
\item In a two-stage registration method, geometric distance and shape-context similarity are used jointly to select and weight correspondences during coarse alignment. A symmetric Gaussian kernel objective is then minimized during refinement.
\item To account for different failure patterns, candidate poses are generated with both symmetric and shape-context-guided coarse alignment at multiple initial kernel widths. All candidates are ranked by the same bidirectional overlap score.
\item For failure detection, the best poses from the two strategies are compared in 3D. The resulting decision is evaluated against repeated initialization of a single method and screening by overlap alone, without training data or a gold standard at the time of registration.
\end{enumerate}

\section{Proposed Method}

\subsection{Overview of the Registration Framework}

\begin{figure}[!htbp]
\centering
\includegraphics[width=\textwidth]{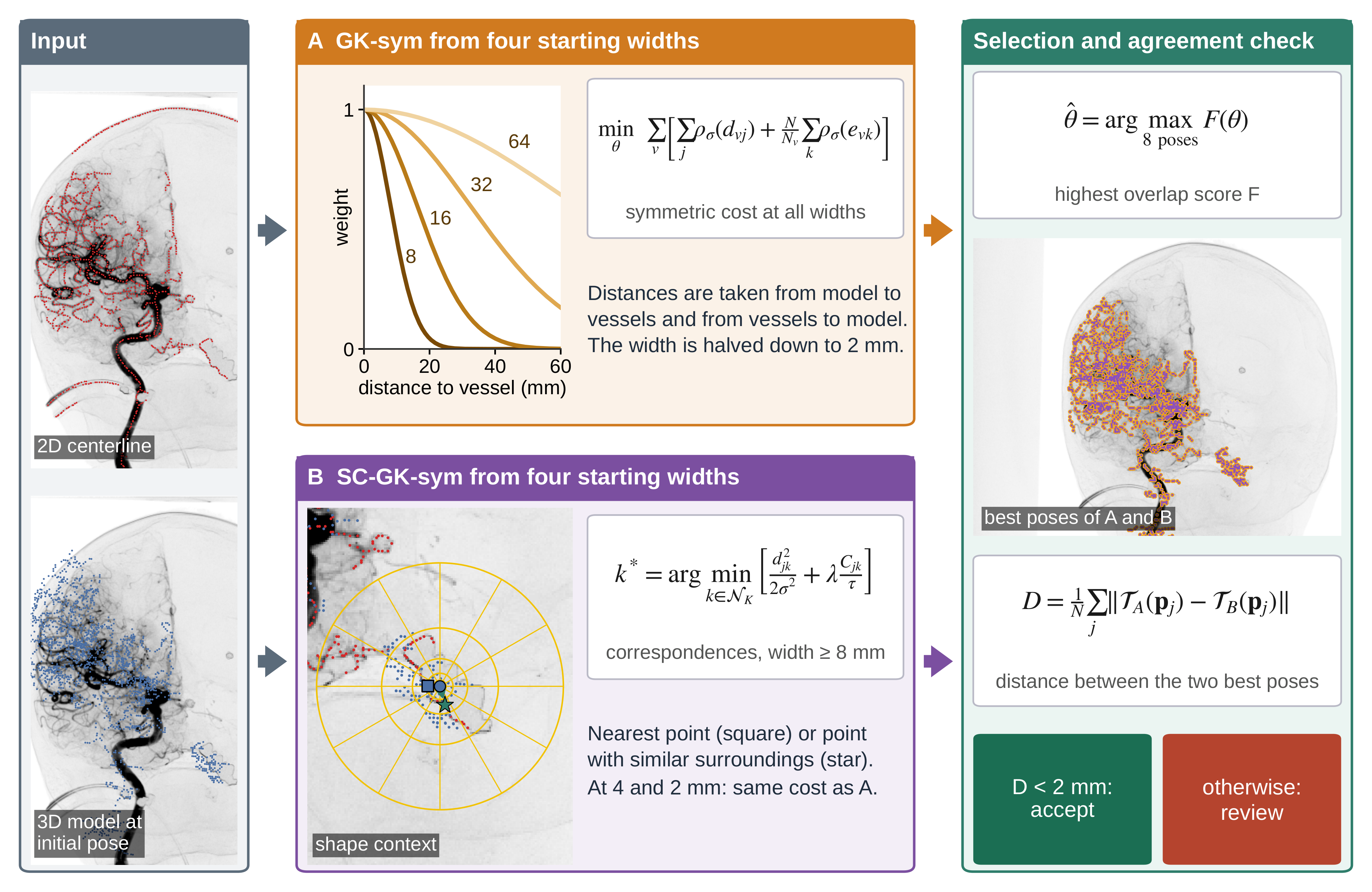}
\caption{Registration scheme, illustrated on Dataset 4 of \cite{mitrovic2013mgp} (AP view). (\textbf{A}) GK-sym; kernel weights for the four starting widths in mm. (\textbf{B}) SC-GK-sym; in this example, the correct candidate (star) is selected over the nearest point (square) on the basis of the joint cost. Red: 2D centerline; blue: projected model. Right: the pose with the highest overlap score is selected and accepted if the best poses of the two methods (orange and purple points) are in agreement.\label{fig:framework}}
\end{figure}

The same 3D centerline, 2D centerlines, calibrated projection geometry and initial pose are used in two registration branches (Figure~\ref{fig:framework}). In symmetric Gaussian kernel registration (GK-sym), alignment is constrained in both directions at every kernel width. In shape-context-guided registration (SC-GK-sym), correspondences are initially established from the projected model to the image with the aid of local vessel patterns. Both branches are refined with the same symmetric objective.

Four initial kernel widths are used per branch. Of the eight resulting poses, the one with the greatest centerline overlap is selected. The best pose from each branch is also retained for a separate agreement check. A large discrepancy between these poses is flagged for review, even if a high overlap score has been obtained.

\subsection{Vessel Centerlines and Projection Geometry}

\subsubsection{Centerline Extraction}

2D centerlines were extracted without training data. The DSA image was block-averaged by a factor of 4 and smoothed (Gaussian, 0.7~pixels), and two maps were computed, a multiscale Frangi vesselness \cite{frangi1998vesselness} (scales 1, 1.5, 2, 3, 4, 6 and 8~pixels, $\beta=0.5$) and the black top-hat contrast (closing with an elliptical element of 41~pixels, followed by Gaussian smoothing with 3~pixels). A pixel was kept if its vesselness was above the 93rd percentile of the positive values and its contrast was above 0.04, or if its contrast alone was above 0.25. The image intensities in the dataset were between 0 and 1 and were used without further normalization. Components of up to 60~pixels were removed, the mask was skeletonized, and skeleton fragments of up to 15~pixels were discarded. Skeleton pixels were converted to millimeters on the detector plane and subsampled on a 2~mm grid, giving 779--1633 points per image. The 3D-DSA volume was block-averaged by a factor of 2, smoothed (Gaussian, 0.6~voxels), thresholded at its brightest 0.4\% of voxels, cleaned of components of up to 200 voxels, closed once with a 6-neighborhood element and skeletonized in 3D. The resulting 2296--3931 centerline points were subsampled on a 2.5~mm grid (1254--2100 points) for registration.

\subsubsection{Rigid Transformation and Projection}

The set of 3D centerline points is denoted by $\{\mathbf{p}_j\}_{j=1}^{N}$, with centroid $\mathbf{c}$. A rigid transformation about the centroid is defined by the pose parameters $\boldsymbol{\theta}=(\boldsymbol{\omega},\mathbf{t})$ as
\begin{equation}
\mathcal{T}_{\boldsymbol{\theta}}(\mathbf{p}) = \mathbf{R}(\boldsymbol{\omega})(\mathbf{p}-\mathbf{c})+\mathbf{c}+\mathbf{t},
\label{eq:transform}
\end{equation}
where $\boldsymbol{\omega}=(\omega_x,\omega_y,\omega_z)$ is the vector of rotations about the fixed axes, applied in the order $\mathbf{R}=\mathbf{R}_z\mathbf{R}_y\mathbf{R}_x$ and given in units of 1/50~rad (so that at a radius of 50~mm, a displacement of about 1~mm is produced per unit), and $\mathbf{t}$ is a translation in millimeters. With the $3\times4$ projection matrix $\mathbf{P}_v$ of view $v$, a model point is projected to $\mathbf{u}_{vj}(\boldsymbol{\theta})=\pi_v(\mathcal{T}_{\boldsymbol{\theta}}(\mathbf{p}_j))$, expressed in millimeters on the detector. The 2D centerline points of view $v$ are $\{\mathbf{q}_{vk}\}_{k=1}^{N_v}$.

\subsection{Complementary Kernel-Based Registration}

\subsubsection{Symmetric Gaussian Kernel Registration (GK-sym)}

The distance $d_{vj}(\boldsymbol{\theta})=\min_k\lVert\mathbf{u}_{vj}(\boldsymbol{\theta})-\mathbf{q}_{vk}\rVert$ is measured from a projected model point to the nearest 2D point and the distance $e_{vk}(\boldsymbol{\theta})=\min_j\lVert\mathbf{u}_{vj}(\boldsymbol{\theta})-\mathbf{q}_{vk}\rVert$ is measured in the opposite direction. With the Welsch kernel \cite{holland1977irls} $\rho_\sigma(d)=\sigma^2(1-e^{-d^2/2\sigma^2})$, which is quadratic for small distances and bounded for large ones, the pose is estimated by minimizing
\begin{equation}
E(\boldsymbol{\theta};\sigma)=\sum_v\Big[\sum_j\rho_\sigma\!\left(d_{vj}(\boldsymbol{\theta})\right)+\frac{N}{N_v}\sum_k\rho_\sigma\!\left(e_{vk}(\boldsymbol{\theta})\right)\Big].
\label{eq:gk}
\end{equation}
In the first sum, distances from the projected model to the vessels are penalized. In the second, a penalty is imposed for incomplete coverage of the 2D tree due to contraction of the projection onto a dense vessel region. The kernel width is halved from a starting width $\sigma_0$ down to 2~mm (for example 32, 16, 8, 4 and 2~mm). At each level, Equation~(\ref{eq:gk}) is minimized three times in succession with the Levenberg--Marquardt algorithm (at most 80 function evaluations, relative parameter tolerance $10^{-5}$), recomputing nearest neighbors inside the residual function. The one-sided version without the second sum is denoted GK.

\subsubsection{Shape-Context-Guided Correspondence Estimation}

In SC-GK-sym, the relative positions of surrounding vessels are incorporated into the choice of a correspondence. This additional information is used only in the coarse stage.

For a point $\mathbf{a}$ of a planar point set, the shape context \cite{belongie2002shape} is the histogram $h_{\mathbf{a}}$ of the positions of all other points relative to $\mathbf{a}$ on a log-polar grid. The descriptor is constructed with 5 rings with radii spaced logarithmically between 2 and $r_{\mathrm{out}}=40$~mm and 12 angular sectors (60 bins), with radii fixed in millimeters. Histograms are normalized to unit sum after adding $10^{-3}$ to each bin, and two descriptors are compared with the $\chi^2$ distance
\begin{equation}
C(\mathbf{a},\mathbf{b})=\frac12\sum_{\ell=1}^{60}\frac{\left[h_{\mathbf{a}}(\ell)-h_{\mathbf{b}}(\ell)\right]^2}{h_{\mathbf{a}}(\ell)+h_{\mathbf{b}}(\ell)}.
\label{eq:chi2}
\end{equation}

\begin{figure}[!htbp]
\centering
\includegraphics[width=15.5cm]{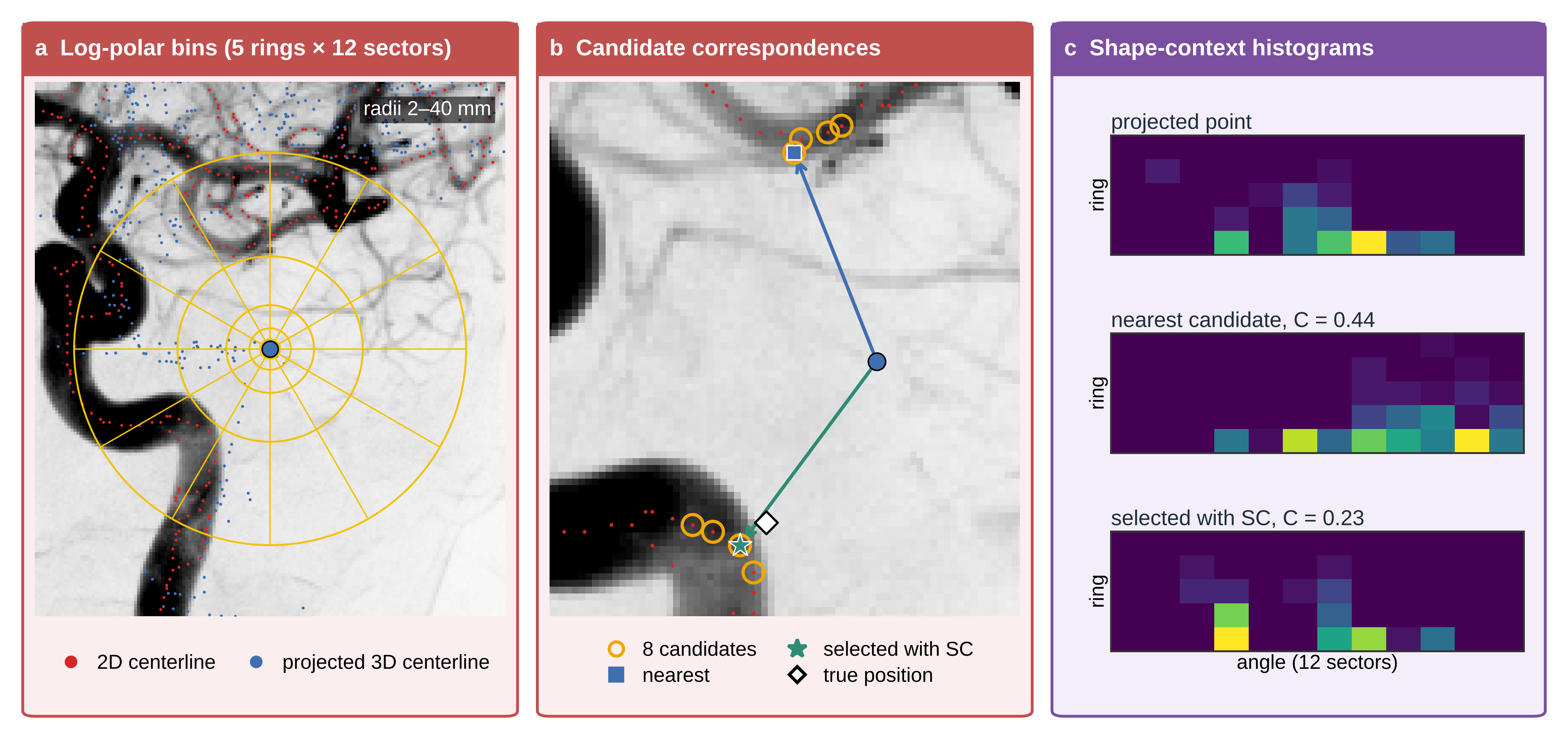}
\caption{Shape context as a correspondence prior (Dataset 1 of \cite{mitrovic2013mgp}, AP view). (\textbf{a}) Log-polar bins centered on one projected 3D centerline point. (\textbf{b}) Among the $K=8$ geometric candidates, the nearest neighbor (square) is on another vessel. The candidate closest to the true position (diamond) is selected by the joint geometric--shape-context cost and marked with a star. (\textbf{c}) Shape-context histograms of the projected point, the nearest neighbor and the selected candidate, with the distance $C$ of Equation~(\ref{eq:chi2}). The example was chosen for illustration; such a clear change to the correct vessel is uncommon. \label{fig:sc}}
\end{figure}

\subsubsection{Two-Stage Optimization (SC-GK-sym)}

In the coarse stage, at kernel widths from $\sigma_0$ down to 8~mm, correspondences and pose are updated alternately. For each projected point $\mathbf{u}_{vj}$, the $K=8$ nearest 2D points are candidates, with geometric distances $d_{jk}$ and shape-context distances $C_{jk}$ (Figure~\ref{fig:sc}). The correspondence and its weight are
\begin{equation}
k^*(j)=\arg\min_{k\in\mathcal{N}_K(j)}\left[\frac{d_{jk}^2}{2\sigma^2}+\lambda\frac{C_{jk}}{\tau}\right],\qquad
w_j=\exp\!\left(-\frac{d_{jk^*}^2}{2\sigma^2}\right)\exp\!\left(-\frac12\left(\frac{C_{jk^*}}{\tau}\right)^2\right),
\label{eq:joint}
\end{equation}

where $\tau$ is the median of $C$ over the nearest-neighbor pairs (plus $10^{-9}$ to exclude division by zero) and $\lambda=1$. The pose is then updated by weighted least squares over the selected pairs (iteratively reweighted least squares \cite{holland1977irls}, at most 6 iterations per kernel width, stopped when all absolute parameter changes are at most 0.02). A histogram is a piecewise-constant function of the pose with no useful gradient; it is therefore used only to choose and weight correspondences, outside the optimizer.

At $\sigma=4$ and 2~mm, the shape-context weights are discarded and Equation~(\ref{eq:gk}) is minimized as in GK-sym. The variant with a one-sided kernel in the fine stage is denoted SC-GK.

\subsubsection{Complementarity of the Coarse Matching Constraints}

In GK-sym, projected points are drawn toward the image centerlines, and coverage of the entire image centerline is encouraged by the reverse term. This constraint is useful when the projection is initially far from its target. In SC-GK-sym, the reverse term is omitted during coarse alignment. A visible branch absent from the 3D model is therefore not explicitly required to have a model counterpart at wide kernel widths. By retaining both strategies, candidate poses can be obtained under both assumptions about model coverage without an initial estimate of how much anatomy is missing.

\subsection{Multi-Scale Candidate Generation and Pose Selection}\label{sec:selection}

Both methods are run from the same initial pose with the starting widths $\sigma_0\in\{8,16,32,64\}$~mm, i.e., eight registrations. Each resulting pose is rated by the overlap score
\begin{equation}
F(\boldsymbol{\theta})=\frac1V\sum_v\frac12\left[\frac1N\sum_j e^{-d_{vj}^2/2\sigma_F^2}+\frac1{N_v}\sum_k e^{-e_{vk}^2/2\sigma_F^2}\right],\qquad \sigma_F=2~\mathrm{mm},
\label{eq:score}
\end{equation}
where $V$ is the number of views. Mutual coverage of the projected model and the 2D centerline is quantified by this score without reference to the gold standard. The pose with the highest score of all eight registrations is selected. Since $\sigma_F$ is equal to the final kernel width, the following identity is obtained by substituting the Welsch kernel into Equation~(\ref{eq:gk}):
\begin{equation}
E(\boldsymbol{\theta};\sigma_F)=2VN\sigma_F^2\left[1-F(\boldsymbol{\theta})\right].
\label{eq:relation}
\end{equation}
The selected pose is therefore the one with the lowest final cost, and the eight registrations can be interpreted as a multi-start minimization of this cost with two different coarse stages. For the same reason, a wrong pose with a good fit to the centerlines cannot be identified from the score alone.

\subsection{Failure Detection by Cross-Method 3D Pose Agreement}\label{sec:check}

The highest-scoring poses of GK-sym and SC-GK-sym are denoted by $\hat{\boldsymbol{\theta}}_A$ and $\hat{\boldsymbol{\theta}}_B$, respectively. The agreement of the two methods is measured on the model points,
\begin{equation}
D=\frac1N\sum_{j=1}^{N}\left\lVert\mathcal{T}_{\hat{\boldsymbol{\theta}}_A}(\mathbf{p}_j)-\mathcal{T}_{\hat{\boldsymbol{\theta}}_B}(\mathbf{p}_j)\right\rVert .
\label{eq:agree}
\end{equation}

The selected pose is accepted if $D<2$~mm and is otherwise flagged for review. This threshold was taken from the benchmark tolerance. In contrast to the overlap score, $D$ is calculated in 3D before projection, so disagreement along the viewing direction is included. Both estimates are obtained during pose selection. No additional registrations or reference pose are required for this check. The complete procedure, with GK-sym and SC-GK-sym denoted by $A$ and $B$, respectively, is summarized in Algorithm~\ref{alg:registration}.

\begin{algofloat}[!htbp]
\caption{Multi-scale registration and cross-method failure detection}\label{alg:registration}
\small
\begin{algorithmic}[1]
\Require 3D and 2D centerlines, projection matrices and initial pose $\boldsymbol{\theta}_0$
\Ensure Selected pose $\hat{\boldsymbol{\theta}}$ and decision (accept or review)
\For{$m\in\{A,B\}$}
  \For{$s\in\{8,16,32,64\}$ mm}
    \State $\boldsymbol{\theta}\gets\boldsymbol{\theta}_0$, $\sigma\gets s$
    \While{$\sigma\geq 8$ mm}
      \If{$m=A$}
        \State $\boldsymbol{\theta}\gets$ symmetric update of $\boldsymbol{\theta}$ at $\sigma$ by Equation~(\ref{eq:gk})
      \Else
        \State $\boldsymbol{\theta}\gets$ weighted update of $\boldsymbol{\theta}$ at $\sigma$ using Equation~(\ref{eq:joint})
      \EndIf
      \State $\sigma\gets\sigma/2$
    \EndWhile
    \State $\boldsymbol{\theta}_{m,s}\gets$ symmetric refinement of $\boldsymbol{\theta}$ at 4 and then 2 mm
  \EndFor
  \State $\hat{\boldsymbol{\theta}}_m\gets\arg\max_{\boldsymbol{\theta}\in\{\boldsymbol{\theta}_{m,s}\}_s} F(\boldsymbol{\theta})$
\EndFor
\State $\hat{\boldsymbol{\theta}}\gets\arg\max_{\boldsymbol{\theta}\in\{\hat{\boldsymbol{\theta}}_A,\hat{\boldsymbol{\theta}}_B\}} F(\boldsymbol{\theta})$
\State $D\gets$ mean point displacement between the two best poses by Equation~(\ref{eq:agree})
\State \Return $(\hat{\boldsymbol{\theta}},\mathrm{accept})$ if $D<2$ mm, otherwise $(\hat{\boldsymbol{\theta}},\mathrm{review})$
\end{algorithmic}
\end{algofloat}

\section{Experimental Design}

\subsection{Clinical Dataset}\label{sec:data}

Clinical images from 10 patients examined by cerebral angiography are available in the 3D-2D-GS-CA dataset \cite{mitrovic2013mgp}. For each patient, the following are provided: a 3D-DSA volume, anteroposterior (AP) and lateral (LAT) 2D-DSA images and the corresponding non-subtracted images (MAX), the calibrated projection geometry of each image, a gold-standard registration, target points for error computation, 400 standardized initial displacements whose initial mean target registration error (mTRE) is uniformly distributed between 0 and 20~mm, and the registration results of the MGP method of the dataset authors. The data are anonymized and publicly available.

\subsection{Evaluation Metrics}

The standardized protocol \cite{vandekraats2005standardized,mitrovic2013mgp} was followed. For biplane registration, the error is the mTRE over the $M$ target points $\mathbf{x}_i$, $\mathrm{mTRE}(\mathbf{T})=\frac{1}{M}\sum_i\lVert\mathbf{T}\mathbf{x}_i-\mathbf{T}_g\mathbf{x}_i\rVert$, where $\mathbf{T}$ and $\mathbf{T}_g$ are the estimated and gold-standard poses. Depth cannot be recovered from a single view, so single-view registration is assessed by the mean reprojection distance (mRPD), the mean distance from the gold-standard point $\mathbf{T}_g\mathbf{x}_i$ to the line through the registered point $\mathbf{T}\mathbf{x}_i$ and the projection of $\mathbf{T}_g\mathbf{x}_i$ on the detector. Both measures and the success criterion (mRPD for one view, mTRE for two views, at most 2~mm) were taken from the evaluation code distributed with the dataset. In the text of \cite{mitrovic2013mgp}, the mRPD is defined with the line through the X-ray source and the registered point instead; with that definition, changes in single-view success rates were limited to 0.3 percentage points for the shape-context methods with a starting width of 32~mm and 1.2 points for MGP. The reported measures are the success rate (SR), the error of successful registrations (mean $\pm$ standard deviation) and the capture range (CR), defined as the lower edge of the first 1~mm bin of initial mTRE in which the success rate is below 95\%. Because single-view failures are observed at every initial error in some datasets, the pooled single-view capture range is often 0; the success rate is therefore used as the primary single-view measure.

Registration success was assessed before the agreement check. For failure detection, a failure was defined as a selected pose outside the benchmark tolerance. The fraction of failed registrations flagged for review, the fraction of all trials accepted (coverage) and the fraction of accepted poses meeting the tolerance were calculated separately. The primary registration outcome was averaged with equal weight across conditions. Detection and acceptance rates were pooled over trials unless otherwise stated.

\subsection{Comparative Methods}

ICP \cite{besl1992icp} and rigid coherent point drift (CPD) \cite{myronenko2010cpd} were adapted to projection and were evaluated with the same centerlines, projection geometry and initial displacements. In ICP, model-to-target nearest neighbors and unweighted least squares were used (up to 60 iterations). In CPD, an outlier weight of 0.2 and a limit of 150 iterations were used. With the usual initial variance, computed from all point pairs, successful CPD registration was achieved in only 3 of 60 single-view trials even with ideal 2D centerlines (the projected gold-standard model), because of projection contraction under a wide initial kernel. Its initial kernel width was therefore set to 8~mm, the best of 4, 8, 16 and 32~mm on ideal data (59 of 60 successful). On the clinical images, lower success rates were obtained with wider kernels (AP/LAT view 74.0\%/20.5\% at 16~mm and 38.5\%/0\% at 32~mm, $n=200$ each). For the MGP method of the dataset authors, in which the 3D centerline is matched to 2D intensity gradients without segmentation, the published registration matrices were evaluated with the same protocol \cite{mitrovic2013mgp}.

\subsection{Experimental Conditions}\label{sec:exp}

For the comparison of fixed starting widths, GK, GK-sym, SC-GK and SC-GK-sym were run on all 400 displacements of each dataset with starting widths of 32~mm and 8~mm (biplane at 8~mm: 100 displacements). A registration trial is the registration of one dataset from one initial displacement under one condition. In the other experiments, displacements were sampled at a fixed stride. The full 0--20~mm range was covered because the displacements are ordered by initial error.

The procedure in Algorithm~\ref{alg:registration} was evaluated in 12 conditions with four kinds of input:

\begin{itemize}
\item Original displacements: AP and LAT (40 displacements per dataset) and biplane (20 per dataset).
\item Doubled displacements: rotation and translation doubled, initial mTRE up to about 40~mm; AP and LAT (50 per dataset) and biplane (25 per dataset).
\item Raised 3D threshold: the 3D model was extracted again from the 3D-DSA volume with only the brightest 0.2\% or 0.1\% of voxels instead of 0.4\%, so that thin and faint vessels were excluded; on average, 51\% and 23\% of the original centerline remained (within 2~mm). AP and LAT, 20 per dataset.
\item One region: only the 50\% of the 3D centerline closest to a random point was kept, as with a restricted field of view. AP and LAT, 40 per dataset.
\end{itemize}
In total, 3850 trials were conducted. In each trial, four starting widths were tested for each of five methods (GK, GK-sym, two-stage without shape context, SC-GK and SC-GK-sym).

Further kinds of degraded input were tested at a fixed width of 8~mm. In addition to the conditions above, 75\% or 25\% of the model was kept as one region, the thinnest 25\% or 50\% of the centerline points (by local vessel radius) were removed, or random segments (8~mm radius) were removed until 25\% or 50\% was missing. On the 2D side, 30\% of the centerline was removed in blocks, 50\% clutter curves were added, or the vesselness threshold was changed to the 88th or 97th percentile.

A total of 373,000 registrations were performed, including 40,000 with simulated centerlines (Appendix~\ref{app:ext}) and runs that are not reported in detail (scaled models, non-subtracted images, variants of the shape-context stage). All methods were implemented in Python 3.12 with NumPy and SciPy and run on desktop computers under Windows~11. Run times were measured in the 3850 trials on a processor with 20 logical cores running 14 processes in parallel.

\subsection{Ablation Studies and Controlled Comparisons}

\subsubsection{Structural Information and Symmetric Constraints}

Two control methods were included. In the first, the effect of shape context was separated from that of the two-stage scheme. The solver, weighting scheme and fine stage of SC-GK-sym were retained, but the nearest neighbor was used as the correspondence and the shape-context factor was omitted from the weight (``two-stage, no SC''). In the second, the effect of the target-to-model term was isolated. The one-sided cost (GK) was minimized down to 8~mm and Equation~(\ref{eq:gk}) at 4 and 2~mm.

Two extensions of the method, an additional target-to-model term in the coarse stage and a global search before the registration, are described in Appendix~\ref{app:ext}.

\subsubsection{Number of Registrations and Candidate Selection}

In the initial comparison, eight registrations were performed per trial for the combination and four for each single method. For a comparison with an equal number of registrations, GK-sym and SC-GK-sym were each also run with the four starting widths from a second initial pose (each rotation changed by up to $\pm6^\circ$ and each translation by up to $\pm11$~mm, drawn from uniform distributions with a fixed seed per trial, identical for both methods), for a total of eight registrations per method.

For each trial, the presence of at least one correct candidate among the eight poses was determined using the gold standard. The resulting success rate was used as an upper bound for selection from the same candidates. The gold standard was withheld from the overlap-based selection procedure.

\subsubsection{Failure Detection at Matched Coverage}

The agreement check was compared with a second start of the same method. For a fair comparison, both checks were applied to the same results, namely the best of the four runs of one method. These were checked either against four runs of the same method from the second initial pose or against four runs of the other method, with $D$ as in Equation~(\ref{eq:agree}), so that identical failures were assessed with the same number of additional registrations. Checks were also compared by risk--coverage curves \cite{elyaniv2010selective}, in which the share of wrong poses among accepted results (risk) is plotted against the share of accepted trials (coverage).

To separate detection performance from the number of poses sent for review, the two checks were also compared at the same acceptance rate. For single-view trials, agreement was additionally measured in projection. The distance $D_{\mathrm{proj}}$ was defined as the mean distance from model points at one pose to the corresponding projection rays at the other pose, averaged over both directions. Thresholds were evaluated both at 2~mm and by selecting a threshold on nine patients and applying it to the remaining patient.

\subsection{Statistical Analysis}\label{sec:dev}

Because the same images and centerlines were used for all registrations within a dataset, these registrations were not independent. The dataset (patient) was therefore selected as the unit of analysis. Confidence intervals (95\%) of rates were obtained by a two-level cluster bootstrap \cite{efron1993bootstrap} (datasets, then trials within each dataset; 1000 or 2000 replicates). Paired comparisons were performed with the exact two-sided Wilcoxon signed-rank test \cite{wilcoxon1945} on the 10 per-dataset success rates; the numbers of datasets with a higher and a lower rate are given as ``better/worse''. Datasets with equal rates are dropped by the test, and with 10 datasets the smallest possible $p$ is 0.002. The main comparison is the mean success rate over the 12 conditions, with equal weight per condition, of the combination against each single method with eight registrations. Holm adjustment was applied to these two comparisons \cite{holm1979}. All other $p$-values are exploratory and not adjusted.

The four starting kernel widths, the combination of methods and the agreement rule were selected after the fixed-width results for the same 10 datasets had been examined. Although no parameters were trained, the evaluation was therefore not independent of method development. Before the comparison at equal numbers of registrations, the primary criterion was specified as a higher mean success rate across the 12 conditions for the combination than for either method alone. The comparison of failure checks on the same registration results, the risk--coverage analysis and the evaluation of $D_{\mathrm{proj}}$ were added after this experiment and are exploratory.

\section{Results}

\subsection{Registration Accuracy and Sensitivity to Initial Kernel Width}

With the original displacements and an initial width of 8~mm, the mean errors of successful registrations were 0.28~mm (AP) and 0.30~mm (LAT) for GK-sym and 0.26~mm (AP) and 0.31~mm (LAT) for SC-GK-sym (Table~\ref{tab:main}). In biplane registration, a mean error of 0.32~mm was obtained with both methods.

In the AP view at 32~mm, success rates of 94.9\% and 64.2\% were obtained with SC-GK-sym and GK-sym, respectively (5/0 datasets, $p=0.062$). At 8~mm, the corresponding rates for GK-sym were 93.2\% (AP) and 86.2\% (LAT). The differences relative to GK-sym were $-0.4$ and $-2.3$ percentage points for SC-GK-sym ($p=0.715$ and 0.375). With two views, success rates of at least 98\% were obtained with all kernel methods.

\begin{table}[!htbp]
\caption{Success rate (SR) for two starting kernel widths on all displacements (single view $n=4000$; biplane $n=4000$ at 32~mm and $n=1000$ at 8~mm), with 95\% confidence intervals. Error (mean $\pm$ standard deviation) and capture range (CR) refer to the 8~mm column.\label{tab:main}}
\centering\small
\begin{adjustbox}{max width=\textwidth}\begin{tabular}{lccccc}
\toprule
\textbf{Method} & \textbf{SR (\%), start 32~mm} & \textbf{SR (\%), start 8~mm} & \textbf{$\Delta$ (pp)} & \textbf{Error of successes (mm)} & \textbf{CR (mm)} \\
\midrule
\multicolumn{6}{l}{\textit{AP view}} \\
GK & 42.3 [14.9, 68.2] & 60.9 [37.9, 80.5] & +18.6 & 0.32 $\pm$ 0.21 & 0 \\
GK-sym & 64.2 [34.6, 89.6] & 93.2 [88.5, 97.1] & +29.0 & 0.28 $\pm$ 0.26 & 11 \\
SC-GK & 87.6 [67.2, 99.2] & 73.5 [54.7, 86.8] & -14.0 & 0.31 $\pm$ 0.20 & 0 \\
SC-GK-sym & 94.9 [85.0, 99.9] & 92.9 [87.8, 96.4] & -2.0 & 0.26 $\pm$ 0.24 & 12 \\
ICP & -- & 10.9 [0.0, 26.2] & -- & 0.87 $\pm$ 0.23 & 0 \\
CPD\textsuperscript{b} & -- & 82.8 [62.2, 96.4] & -- & 0.26 $\pm$ 0.27 & 0 \\
MGP\textsuperscript{a} & -- & 92.2 [88.7, 95.5] & -- & 0.55 $\pm$ 0.29 & 11 \\
\midrule
\multicolumn{6}{l}{\textit{LAT view}} \\
GK & 14.0 [0.0, 35.5] & 36.8 [16.8, 58.5] & +22.7 & 0.35 $\pm$ 0.16 & 0 \\
GK-sym & 58.3 [28.7, 87.7] & 86.2 [79.6, 92.4] & +27.9 & 0.30 $\pm$ 0.12 & 8 \\
SC-GK & 64.3 [42.1, 82.0] & 68.8 [64.0, 74.1] & +4.4 & 0.38 $\pm$ 0.16 & 7 \\
SC-GK-sym & 71.8 [50.4, 89.1] & 83.9 [77.3, 89.5] & +12.1 & 0.31 $\pm$ 0.12 & 10 \\
ICP & -- & 0.0 [0.0, 0.0] & -- & -- & 0 \\
CPD\textsuperscript{b} & -- & 63.8 [52.0, 75.4] & -- & 0.32 $\pm$ 0.13 & 4 \\
MGP\textsuperscript{a} & -- & 73.2 [67.7, 78.2] & -- & 0.61 $\pm$ 0.37 & 5 \\
\midrule
\multicolumn{6}{l}{\textit{Biplane}} \\
GK & 99.98 [99.9, 100.0] & 100.0 [100.0, 100.0] & +0.0 & 0.37 $\pm$ 0.15 & 20 \\
GK-sym & 100.0 [100.0, 100.0] & 100.0 [100.0, 100.0] & +0.0 & 0.32 $\pm$ 0.13 & 20 \\
SC-GK & 100.0 [100.0, 100.0] & 98.2 [96.7, 99.4] & -1.8 & 0.37 $\pm$ 0.15 & 17 \\
SC-GK-sym & 100.0 [100.0, 100.0] & 99.0 [97.8, 99.9] & -1.0 & 0.32 $\pm$ 0.13 & 17 \\
ICP & -- & 28.2 [5.6, 54.4] & -- & 1.38 $\pm$ 0.35 & 0 \\
CPD\textsuperscript{b} & -- & 97.6 [92.4, 100.0] & -- & 0.34 $\pm$ 0.16 & 13 \\
MGP\textsuperscript{a} & -- & 98.6 [97.5, 99.5] & -- & 0.42 $\pm$ 0.23 & 19 \\
\bottomrule
\end{tabular}
\end{adjustbox}

\vspace{4pt}\noindent{\footnotesize{No kernel width is defined for ICP. Its rates are listed in the 8~mm column. \textsuperscript{a} Published registration matrices, evaluated with the same protocol. \textsuperscript{b} Initial kernel width 8~mm, subset of displacements (single view $n=500$, biplane $n=250$).}}
\end{table}

\subsection{Effect of Shape-Context Guidance}

At the initial poses (10 datasets, two views, 10 displacements each), 19\% of the nearest neighbors and 24\% of the points selected with Equation~(\ref{eq:joint}) at $\sigma=8$~mm were within 4~mm of the true position.

\begin{figure}[!htbp]
\centering
\includegraphics[width=\linewidth]{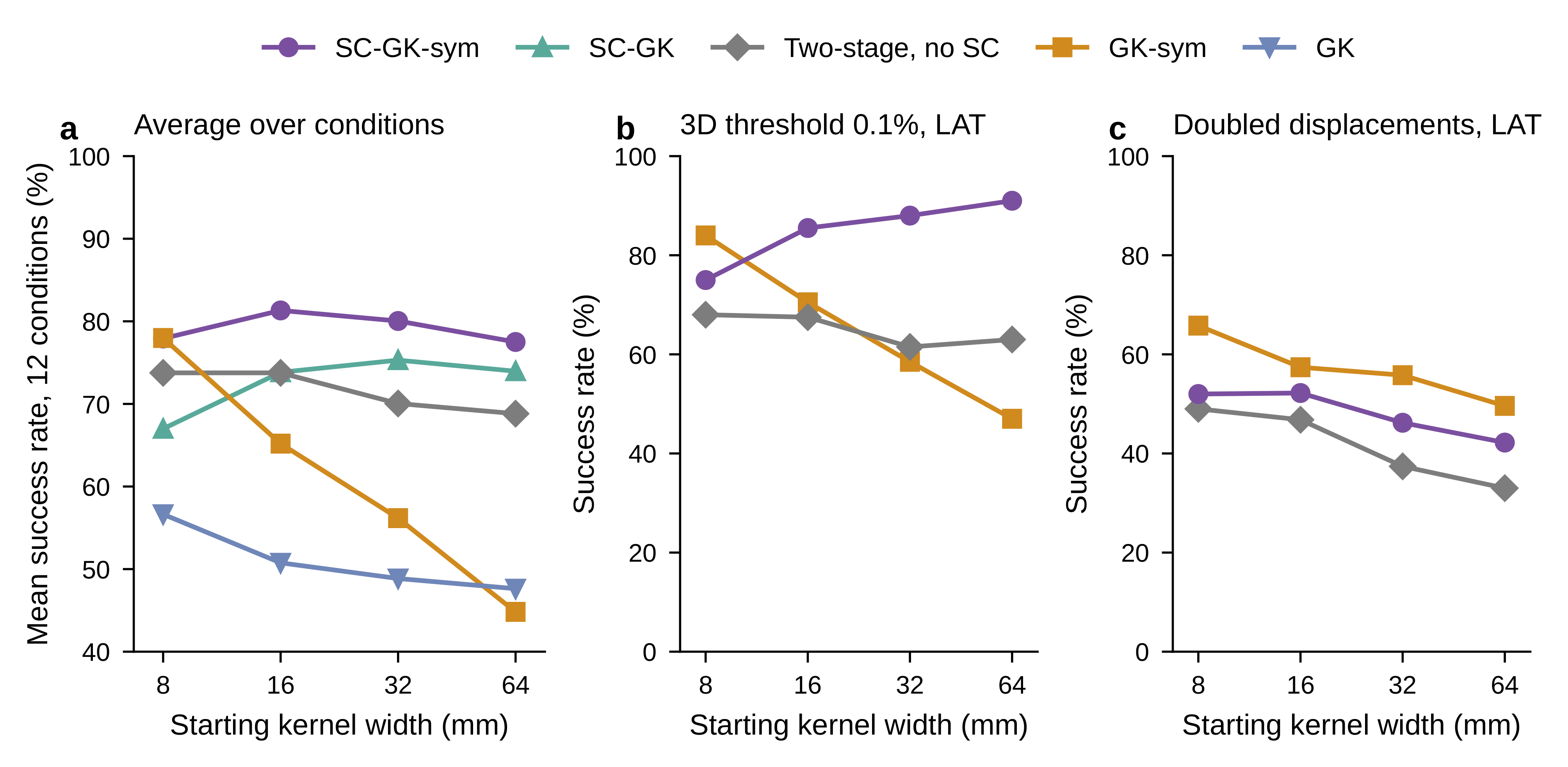}
\caption{Success rate against the starting kernel width. (\textbf{a}) Mean of the 12 conditions. (\textbf{b}) LAT view, 3D model extracted with the brightest 0.1\% of voxels. (\textbf{c}) LAT view, doubled displacements. Results for GK-sym, SC-GK-sym and the control without shape context are shown in panels (\textbf{b},\textbf{c}).\label{fig:width}}
\end{figure}

Across the 12 conditions, mean success rates for GK-sym ranged from 78.0\% at 8~mm to 44.8\% at 64~mm, while those for SC-GK-sym were between 77.5\% and 81.3\% (Figure~\ref{fig:width}a, Table~\ref{tab:width}). For the control without shape context, success rates were between 68.8\% and 73.8\%, so most of this stability can be attributed to the two-stage scheme. Relative to the two-stage control, gains of 4.2, 7.6, 10.0 and 8.7 percentage points were obtained with shape context at 8, 16, 32 and 64~mm ($p=0.002$ each). Higher success rates were obtained with shape context in 45 of the 48 combinations of condition and width, with no change in the other 3. In the LAT view, however, lower success rates were also observed with wider kernels for SC-GK-sym (83.8\% at 8~mm and 60.8\% at 64~mm for the original displacements), and for doubled displacements its success rate was lower than that of GK-sym at every width (Figure~\ref{fig:width}c).

\subsection{Complementary Failure Patterns under Displacement and Model Loss}

Results for the individual methods at a fixed starting width of 8~mm are listed in Table~\ref{tab:degraded}. With half of the model in one region, registration with GK-sym was successful in only 33.3\% (AP) and 40.0\% (LAT) of the trials and with SC-GK-sym in 61.3\% and 55.0\% ($p=0.002$ each). With the target-to-model term omitted above 4~mm, the success rate of the control was 53.8\% in the AP view ($p=0.006$ against GK-sym), so much of the loss in this view could be attributed to this term. In the LAT view, no significant difference was observed after omission of the term at 8~mm (37.3\%, $p=0.422$) but a significant difference was observed at a starting width of 16~mm (30.5\% vs. 9.3\%, $p=0.002$).

No such advantage was observed for SC-GK-sym when the missing vessels were spread over the tree, as with a raised threshold, removal of thin vessels or random gaps. No significant difference was found between the two methods in the AP view ($p\geq0.188$), and a higher rate was obtained with GK-sym in five of the six LAT conditions, by 6.5--9.0 percentage points ($p=0.031$--0.133). With doubled displacements, registration with SC-GK-sym was successful in 67.8\% (AP) and 52.0\% (LAT) of the trials and with GK-sym in 80.0\% and 65.8\% ($p=0.037$ and 0.006). Good results were obtained with CPD on incomplete models in the AP view and the highest success rate was obtained with CPD in the LAT view when only the brightest 0.1\% of voxels were kept (90.0\%), but lower success rates were observed with CPD in most other LAT conditions.

\begin{table}[!htbp]
\caption{Single-view success rate (\%) with incomplete 3D models and degraded 2D centerlines at a fixed starting width of 8~mm ($n=400$ per method for ``one region'', otherwise $n=200$). Highest value per view in bold.\label{tab:degraded}}
\centering\small
\begin{adjustbox}{max width=\textwidth}\begin{tabular}{lcccccccc}
\toprule
 & \multicolumn{4}{c}{\textbf{AP}} & \multicolumn{4}{c}{\textbf{LAT}} \\
\cmidrule(lr){2-5}\cmidrule(lr){6-9}
\textbf{Input} & GK & GK-sym & CPD & SC-GK-sym & GK & GK-sym & CPD & SC-GK-sym \\
\midrule
75\% kept, one region & 56.0 & 71.0 & 82.5 & \textbf{83.8} & 41.0 & 69.0 & 58.8 & \textbf{73.3} \\
50\% kept, one region & 38.8 & 33.3 & 60.5 & \textbf{61.3} & 26.8 & 40.0 & 43.5 & \textbf{55.0} \\
25\% kept, one region & 19.5 & 7.5 & 22.0 & \textbf{34.8} & 16.5 & 16.8 & 23.5 & \textbf{30.0} \\
3D threshold: 0.2\% of voxels & 71.0 & 92.0 & 88.5 & \textbf{93.5} & 58.0 & \textbf{93.5} & 75.0 & 87.0 \\
3D threshold: 0.1\% of voxels & 65.5 & 74.5 & \textbf{82.5} & 80.5 & 59.5 & 84.0 & \textbf{90.0} & 75.0 \\
Thinnest 25\% removed & 63.5 & 85.0 & 83.0 & \textbf{93.0} & 50.0 & \textbf{90.0} & 67.0 & 82.5 \\
Thinnest 50\% removed & 71.5 & \textbf{96.0} & 89.5 & 93.5 & 64.5 & \textbf{94.5} & 81.5 & 86.0 \\
Random gaps, 25\% removed & 61.5 & 89.0 & 78.0 & \textbf{90.0} & 30.5 & \textbf{80.5} & 56.5 & 73.5 \\
Random gaps, 50\% removed & 44.0 & 78.0 & 63.5 & \textbf{78.5} & 28.5 & 64.5 & 44.0 & \textbf{65.5} \\
\midrule
2D: 30\% removed in blocks & 50.5 & 64.5 & 72.0 & \textbf{83.5} & 20.0 & 63.0 & 43.5 & \textbf{63.5} \\
2D: 50\% clutter added & 47.0 & 78.0 & 82.0 & \textbf{88.0} & 38.5 & \textbf{77.0} & 67.0 & 74.5 \\
2D: low vesselness threshold & 62.0 & 91.5 & 87.0 & \textbf{92.5} & 48.5 & \textbf{92.5} & 73.5 & 82.5 \\
2D: high vesselness threshold & 20.0 & 44.5 & 34.5 & \textbf{63.5} & 4.5 & 42.0 & 24.0 & \textbf{43.5} \\
\bottomrule
\end{tabular}
\end{adjustbox}
\end{table}

\subsection{Multi-Scale Pose Selection at Equal Registration Counts}

When the best of the four starting widths was selected by the overlap score, the mean success rate was increased to 82.7\% for GK-sym and 86.7\% for SC-GK-sym, compared with 78.0\% and 81.3\% at the best fixed width (Table~\ref{tab:select}). The weaknesses of both methods were still evident. The success rate for SC-GK-sym was only 60.8\% with doubled displacements in the LAT view, and that for GK-sym was 35.0\% (AP) and 40.8\% (LAT) with one region of the model.

\begin{figure}[!htbp]
\centering
\includegraphics[width=15.5cm]{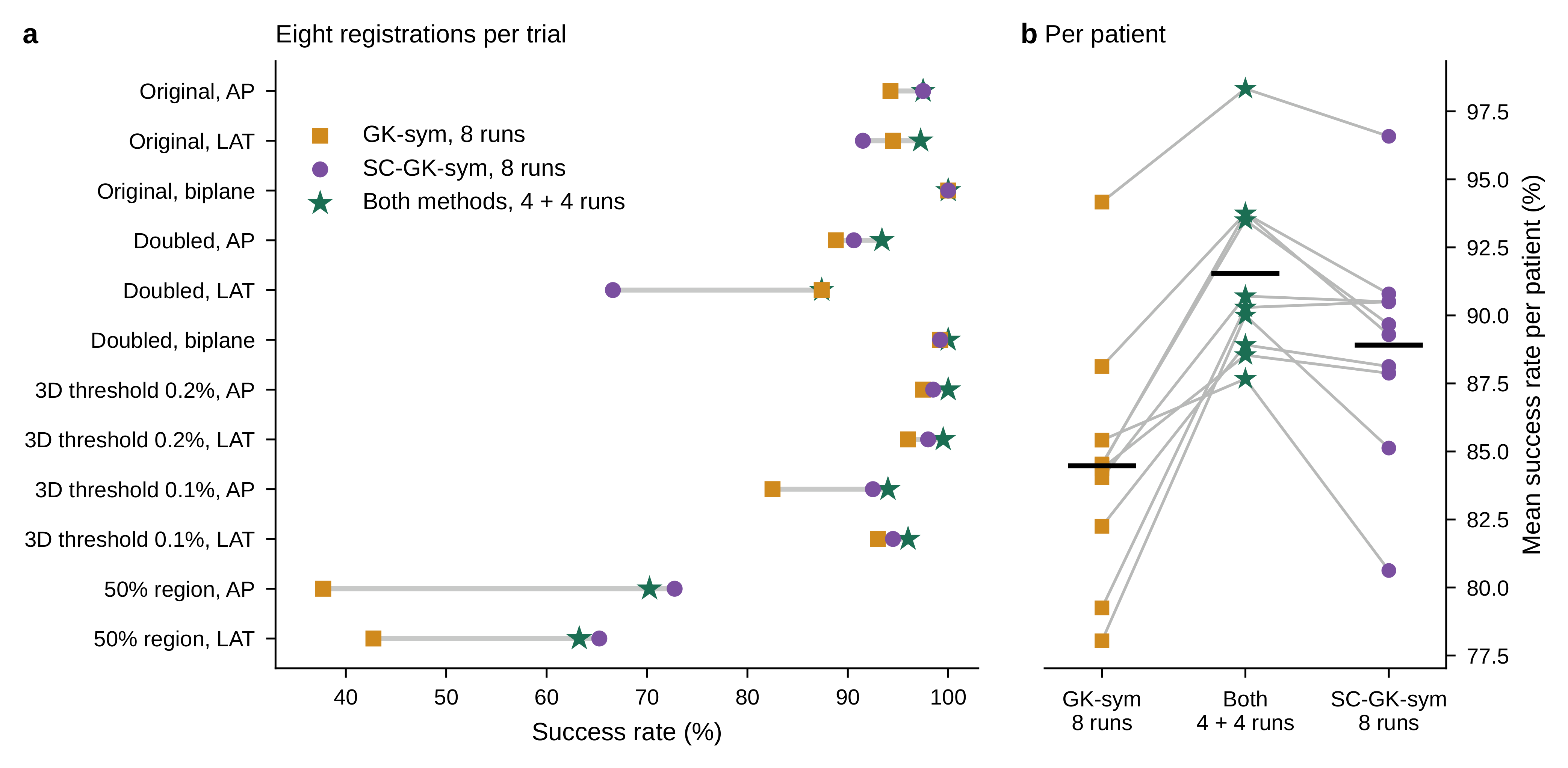}
\caption{Comparison at eight registrations per trial. (\textbf{a}) Success rate per condition. (\textbf{b}) Mean over the 12 conditions for each patient (lines) and over all patients (bars).\label{fig:select}}
\end{figure}

With eight registrations per trial, the mean success rate was 91.5\% for the combination, 84.5\% for GK-sym and 88.9\% for SC-GK-sym (Figure~\ref{fig:select}). The gain was 7.1 percentage points over GK-sym (95\% CI 5.3 to 9.0, 10/0 datasets, $p=0.002$) and 2.6 points over SC-GK-sym (1.3 to 4.0, 9/1, $p=0.006$). Both differences were significant after Holm adjustment. The rates of the individual patients are listed in Table~\ref{tab:patient}. When any one dataset was left out, the gains were still at least 6.5 and 2.1 points; without the two one-region conditions, they were 3.2 and 3.6 points ($p=0.008$ and 0.004). With the one-region model, SC-GK-sym with eight registrations was slightly better than the combination (72.8\% vs. 70.3\% in AP and 65.3\% vs. 63.3\% in LAT, $p=0.125$ and 0.172).

The largest differences between the single methods were observed under different conditions (Table~\ref{tab:select}). With eight runs and doubled displacement in the LAT view, success rates of 87.4\% for GK-sym and 66.6\% for SC-GK-sym were obtained. With only one region of the model in the AP view, the corresponding rates were 37.8\% and 72.8\%. The rates for the combination were 87.4\% and 70.3\% in these two conditions, respectively.

At least one correct candidate was available in 91.9\% of trials on average across conditions. The success rate after overlap-based selection was 91.5\%, only 0.4 percentage points below the upper bound for these eight candidates.

\begin{table}[!htbp]
\caption{Success rate (\%) after selection by the overlap score. Four runs: four starting widths. Eight runs: four widths from two starting poses, or both methods with four widths. ``Any correct'': at least one of the eight poses of the combination was correct. Highest value with eight runs in bold.\label{tab:select}}
\centering\footnotesize\setlength{\tabcolsep}{4.5pt}
\begin{adjustbox}{max width=\textwidth}\begin{tabular}{llccccccc}
\toprule
 & & & \multicolumn{2}{c}{\textbf{4 runs}} & \multicolumn{3}{c}{\textbf{8 runs}} & \\
\cmidrule(lr){4-5}\cmidrule(lr){6-8}
\textbf{Condition} & \textbf{View} & \textbf{$n$} & \textbf{GK-sym} & \textbf{SC-GK-sym} & \textbf{GK-sym} & \textbf{SC-GK-sym} & \textbf{Both (4 + 4)} & \textbf{Any correct} \\
\midrule
Original displacements & AP & 400 & 94.0 & 97.0 & 94.3 & \textbf{97.5} & \textbf{97.5} & 97.5 \\
 & LAT & 400 & 93.5 & 88.8 & 94.5 & 91.5 & \textbf{97.3} & 97.3 \\
 & biplane & 200 & 100.0 & 100.0 & \textbf{100.0} & \textbf{100.0} & \textbf{100.0} & 100.0 \\
Doubled displacements & AP & 500 & 86.2 & 87.4 & 88.8 & 90.6 & \textbf{93.4} & 93.4 \\
 & LAT & 500 & 83.4 & 60.8 & \textbf{87.4} & 66.6 & \textbf{87.4} & 87.4 \\
 & biplane & 250 & 99.2 & 99.2 & 99.2 & 99.2 & \textbf{100.0} & 100.0 \\
3D threshold raised (0.2\% of voxels) & AP & 200 & 97.0 & 97.5 & 97.5 & 98.5 & \textbf{100.0} & 100.0 \\
 & LAT & 200 & 95.0 & 97.0 & 96.0 & 98.0 & \textbf{99.5} & 99.5 \\
3D threshold raised (0.1\% of voxels) & AP & 200 & 79.0 & 89.5 & 82.5 & 92.5 & \textbf{94.0} & 94.0 \\
 & LAT & 200 & 89.0 & 91.5 & 93.0 & 94.5 & \textbf{96.0} & 96.0 \\
50\% of the model (one region) & AP & 400 & 35.0 & 69.8 & 37.8 & \textbf{72.8} & 70.3 & 72.5 \\
 & LAT & 400 & 40.8 & 61.5 & 42.8 & \textbf{65.3} & 63.3 & 65.8 \\
\midrule
\textbf{Mean of the 12 conditions} & & & 82.7 & 86.7 & 84.5 & 88.9 & 91.5 & 91.9 \\
\bottomrule
\end{tabular}
\end{adjustbox}
\end{table}

\subsection{Failure Detection by Cross-Method Agreement}

\subsubsection{Acceptance and Detection Rates}

Decisions for all trials are listed in Table~\ref{tab:accept}. With the threshold of 2~mm, 2777 of the 3850 trials were accepted (72.1\%, 95\% CI 68.1 to 76.3), and 2756 of the accepted poses were correct (99.2\%, 98.7 to 99.7). In the individual patients, 97.3\%--100\% of the accepted poses were correct (Table~\ref{tab:patient}). Of the 404 failures, 383 were flagged (94.8\%, 91.3 to 97.8), and 690 correct poses were also flagged (20.0\% of all correct poses). Over all trials, 89.5\% of the selected poses were correct; this pooled rate is distinct from the 91.5\% in Table~\ref{tab:select}, where equal weight was assigned to each condition.

In 2617 trials, $D$ was below 0.5~mm, and nearly identical poses were obtained with both methods (Figure~\ref{fig:accept}a). Similar results were obtained with thresholds between 0.5 and 5~mm, with 98.9\%--99.4\% of the accepted poses correct. The threshold was also chosen on nine datasets, as the largest value up to 5~mm with at least 99\% correct acceptances, and applied to the tenth. In this test, 73.7\% of the trials were accepted, 99.0\% of them correctly, and 93.1\% of the failures were flagged.

\subsubsection{Comparison with Repeated Initialization and Overlap Scoring}

A second start of the same method was a weaker check (Table~\ref{tab:checks}). For the same set of results, 96.7\% of SC-GK-sym failures were flagged by comparison with GK-sym, compared with 74.8\% by a second start of SC-GK-sym. For the failures of GK-sym, the values were 97.2\% and 61.2\%. More failures were flagged by comparison with the other method in all 10 datasets ($p=0.002$ in both comparisons).

At a matched acceptance rate of 72.1\%, 96.7\% of SC-GK-sym failures were detected by comparison with GK-sym and 84.3\% by repeated initialization of SC-GK-sym. For GK-sym failures, the corresponding rates were 97.2\% and 74.1\%. These comparisons were made on the best pose from four runs of one method. The overall detection rate of 94.8\% was calculated on the pose selected from all eight runs.

\begin{figure}[!htbp]
\centering
\includegraphics[width=15.5cm]{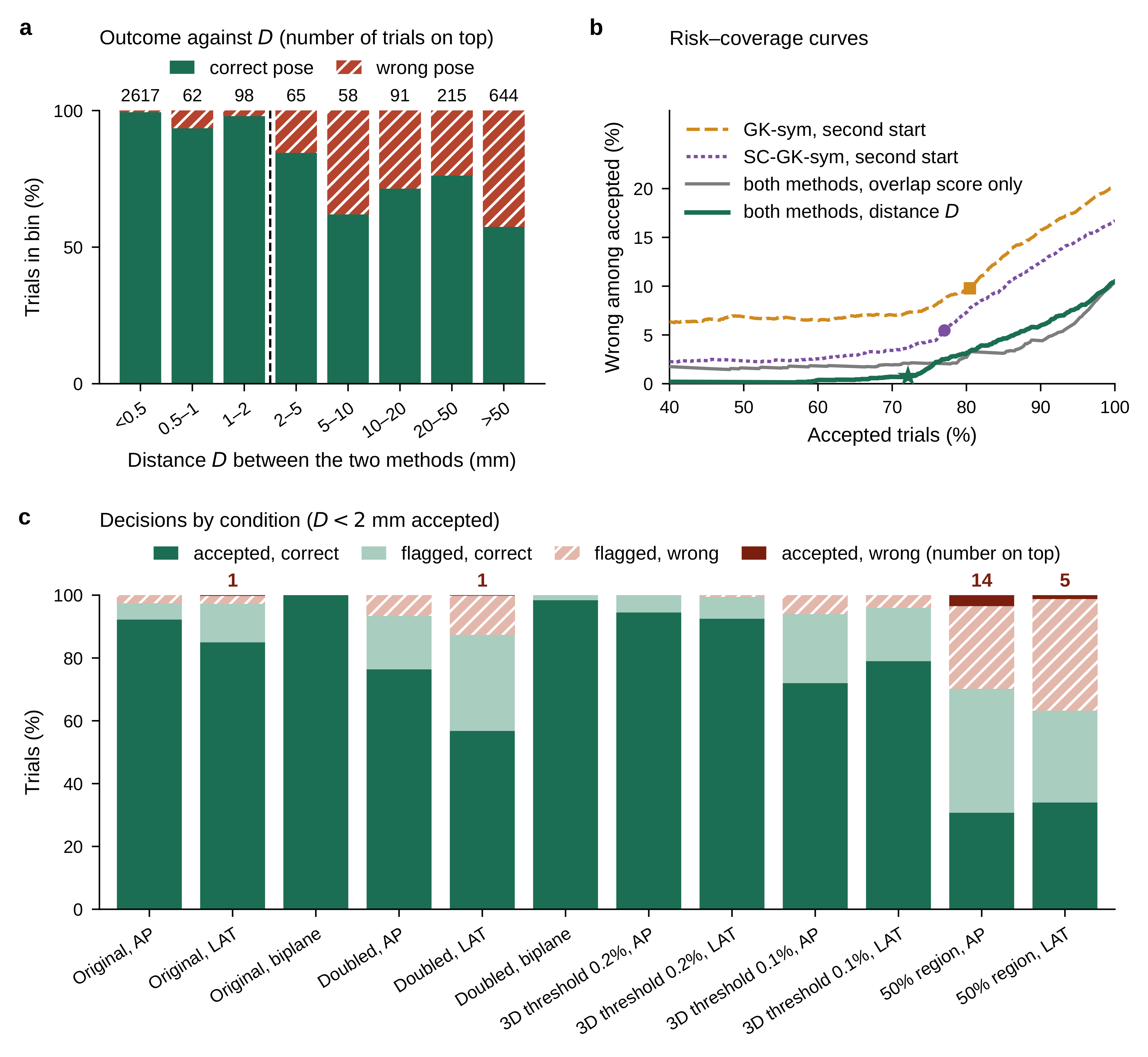}
\caption{Agreement check. (\textbf{a}) Correctness of the selected pose against the distance $D$ between the best poses of the two methods; the acceptance threshold is indicated by the dashed line. (\textbf{b}) Share of wrong poses among the accepted ones against the share of accepted trials. For the solid curves, the combined results were ranked by $D$ or by the overlap score. For the other two curves, the best result of four runs of a single method was ranked by its distance from the result of a second start of that method. A threshold of 2~mm is indicated by the symbols. (\textbf{c}) Decisions in the 12 conditions.\label{fig:accept}}
\end{figure}

The combined results were also ranked by agreement or by overlap alone (Figure~\ref{fig:accept}b). At 72.1\% accepted trials, 0.8\% of the accepted poses were wrong when the trials were ranked by $D$ and 2.1\% when they were ranked by the overlap score alone. Above about 76\%, lower risk was observed with the overlap score, because correct and incorrect poses were poorly distinguished by $D$ in cases of disagreement.

\begin{table}[!htbp]
\caption{Decisions of the agreement check with a threshold of 2~mm (number of trials). The last row is the confusion matrix over all trials.\label{tab:accept}}
\centering\small
\begin{adjustbox}{max width=\textwidth}\begin{tabular}{llccccccc}
\toprule
\textbf{Condition} & \textbf{View} & \textbf{Trials} & \multicolumn{2}{c}{\textbf{Accepted}} & \multicolumn{2}{c}{\textbf{Flagged}} & \textbf{Accepted} & \textbf{Correct among} \\
 & & & \textbf{correct} & \textbf{wrong} & \textbf{correct} & \textbf{wrong} & \textbf{(\%)} & \textbf{accepted (\%)} \\
\midrule
Original displacements & AP & 400 & 369 & 0 & 21 & 10 & 92.3 & 100.0 \\
 & LAT & 400 & 340 & 1 & 49 & 10 & 85.3 & 99.7 \\
 & biplane & 200 & 200 & 0 & 0 & 0 & 100.0 & 100.0 \\
Doubled displacements & AP & 500 & 382 & 0 & 85 & 33 & 76.4 & 100.0 \\
 & LAT & 500 & 284 & 1 & 153 & 62 & 57.0 & 99.6 \\
 & biplane & 250 & 246 & 0 & 4 & 0 & 98.4 & 100.0 \\
3D threshold raised (0.2\% of voxels) & AP & 200 & 189 & 0 & 11 & 0 & 94.5 & 100.0 \\
 & LAT & 200 & 185 & 0 & 14 & 1 & 92.5 & 100.0 \\
3D threshold raised (0.1\% of voxels) & AP & 200 & 144 & 0 & 44 & 12 & 72.0 & 100.0 \\
 & LAT & 200 & 158 & 0 & 34 & 8 & 79.0 & 100.0 \\
50\% of the model (one region) & AP & 400 & 123 & 14 & 158 & 105 & 34.3 & 89.8 \\
 & LAT & 400 & 136 & 5 & 117 & 142 & 35.3 & 96.5 \\
\midrule
\textbf{All trials} &  & 3850 & 2756 & 21 & 690 & 383 & 72.1 & 99.2 \\
\bottomrule
\end{tabular}
\end{adjustbox}
\end{table}

\begin{table}[!htbp]
\caption{Two checks applied to the same results: agreement with a second start of the same method and with the other method (threshold 2~mm; 95\% confidence interval in brackets). The checked result is the best of four runs of one method. Last column: failures flagged when the threshold is set so that 72.1\% of the trials are accepted.\label{tab:checks}}
\centering\small
\begin{adjustbox}{max width=\textwidth}\begin{tabular}{llcccc}
\toprule
\textbf{Checked result} & \textbf{Check} & \textbf{Accepted (\%)} & \textbf{Correct among} & \textbf{Failures} & \textbf{Flagged at 72.1\%} \\
 & & & \textbf{accepted (\%)} & \textbf{flagged (\%)} & \textbf{accepted (\%)} \\
\midrule
SC-GK-sym (642 failures) & SC-GK-sym, second start & 77.0 & 94.5 & 74.8 [70.8, 78.6] & 84.3 \\
 & GK-sym & 72.1 & 99.2 & 96.7 [94.0, 98.7] & 96.7 \\
\midrule
GK-sym (781 failures) & GK-sym, second start & 80.5 & 90.2 & 61.2 [55.9, 66.4] & 74.1 \\
 & SC-GK-sym & 72.1 & 99.2 & 97.2 [95.2, 98.8] & 97.2 \\
\bottomrule
\end{tabular}
\end{adjustbox}
\end{table}

\subsubsection{Projection Distance and Shared Failures}

For single-view registration, $D_{\mathrm{proj}}$ was less strict than $D$ at the same threshold of 2~mm. The corresponding acceptance rates were 71.9\% versus 68.6\% of the 3400 trials, but 97.6\% instead of 99.1\% of the accepted poses were correct, and 85.4\% instead of 94.8\% of the failures were flagged (Table~\ref{tab:distance}). In 113 trials, agreement was observed in the projection but not in 3D, and 38 of these were wrong. When the threshold was chosen separately for each distance on nine datasets, the results were almost identical. No advantage was observed when both distances were combined.

Different acceptance rates were observed across conditions (Table~\ref{tab:accept}, Figure~\ref{fig:accept}c). With the original displacements, 92.3\% (AP), 85.3\% (LAT) and 100\% (biplane) of the trials were accepted. With the one-region model, the acceptance rate was reduced to about 35\%. Among the 1073 flagged trials, exactly one of the two methods was correct in 634, and the correct result was selected by the score in 98.4\% of these. In another 66, the single-view criterion was met by both methods despite a difference in depth.

\begin{figure}[!htbp]
\centering
\includegraphics[width=15.5cm]{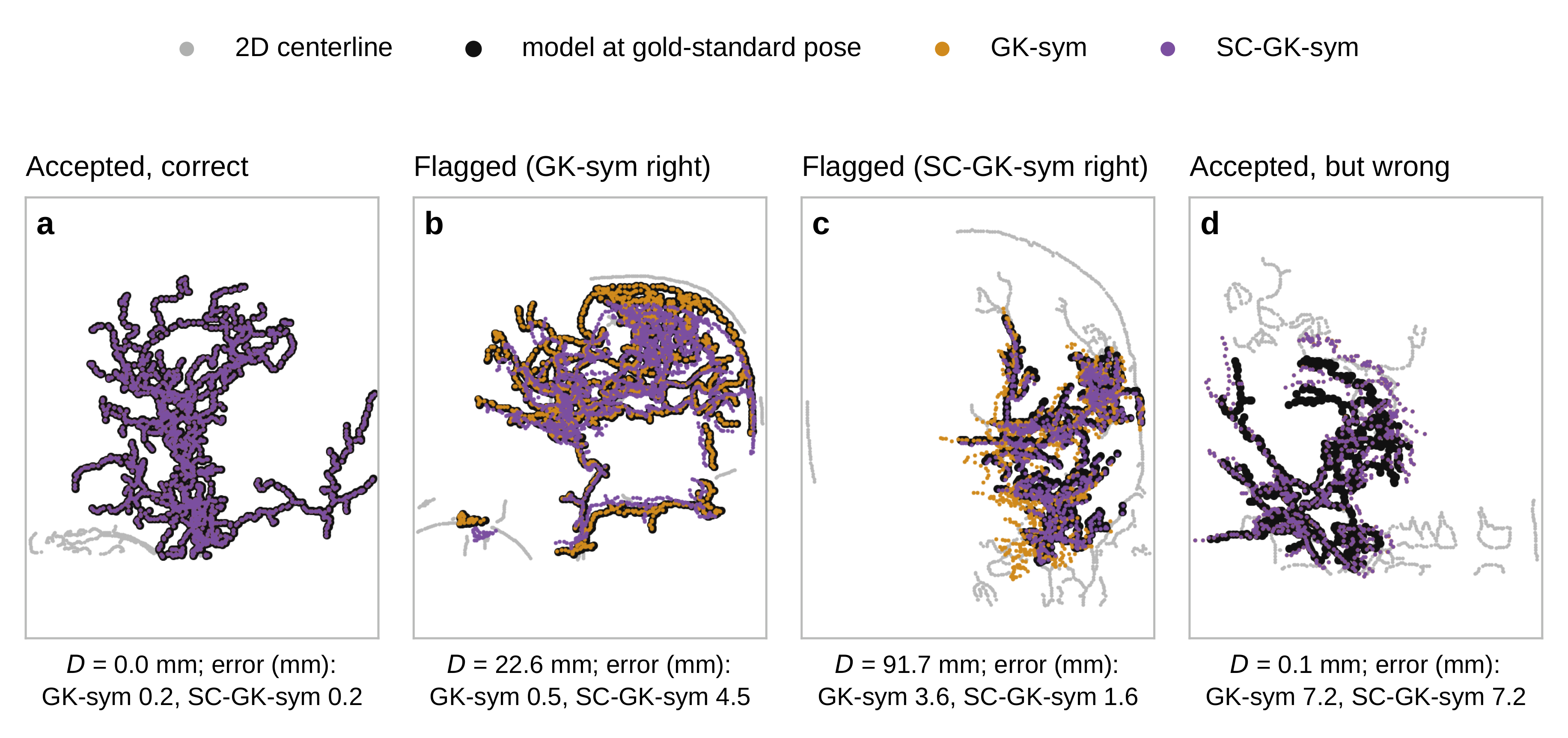}
\caption{Single-view examples: extracted 2D centerlines, the model projected with the gold-standard pose, and the projections at the best pose of each method. (\textbf{a}) LAT view, original displacement. (\textbf{b}) LAT view, doubled displacement. (\textbf{c},\textbf{d}) AP view, one-region model with 50\% of the points. Each example is the middle trial of its group in the order of dataset and displacement. Errors are mRPD. In (\textbf{a},\textbf{d}), the two projections are coincident and the GK-sym points are covered by the SC-GK-sym points.\label{fig:cases}}
\end{figure}

Of the 21 incorrect poses that were accepted, 19 were obtained with the one-region model. In these cases, the same incorrect pose was obtained with both methods (Figure~\ref{fig:cases}d). The median error of the 21 poses was 4.4~mm. In the AP view of this condition, 10.2\% of the accepted poses were wrong.

\subsection{Comparison with Published Results}

On the same original displacements, the combination was more successful than the published MGP registrations in the LAT view (97.3\% vs. 72.5\%, 10/0 datasets, $p=0.002$, $n=400$); the differences in the AP view (97.5\% vs. 93.5\%, $p=0.111$, $n=400$) and with two views (100\% vs. 99.0\%, $p=0.500$, $n=200$) were not significant. For trials in which both methods were successful, the mean error was 0.24 vs. 0.56~mm (AP), 0.31 vs. 0.60~mm (LAT) and 0.32 vs. 0.41~mm (biplane). Results reported by the dataset authors for other methods are also listed in Table~\ref{tab:published}. Similar errors were obtained with the hybrid method MGP+BGB.

\begin{table}[!htbp]
\caption{Results reported by the dataset authors for registration of 3D-DSA to 2D-DSA \cite{mitrovic2013mgp} (400 displacements per dataset, not rerun here) and the combination of this study (40 displacements per dataset, biplane 20). Success rate (\%) / mean error of successful registrations (mm).\label{tab:published}}
\centering\small
\begin{adjustbox}{max width=\textwidth}\begin{tabular}{llccc}
\toprule
\textbf{Method} & \textbf{Type} & \textbf{AP} & \textbf{LAT} & \textbf{Biplane} \\
\midrule
MIP-MI & intensity & 92.4 / 0.26 & 77.4 / 0.30 & 96.7 / 0.23 \\
ICP & centerline (interactive 2D extraction) & 72.5 / 0.32 & 45.1 / 0.41 & 87.3 / 0.35 \\
BGB & gradient & 58.2 / 0.39 & 52.4 / 0.40 & 44.0 / 0.29 \\
MGP & centerline to gradient & 92.2 / 0.55 & 73.2 / 0.61 & 98.6 / 0.42 \\
MGP+BGB & hybrid & 95.5 / 0.28 & 79.5 / 0.28 & 99.2 / 0.20 \\
\midrule
GK-sym and SC-GK-sym combined (this study) & centerline (automatic 2D extraction) & 97.5 / 0.24 & 97.3 / 0.31 & 100.0 / 0.32 \\
\bottomrule
\end{tabular}\end{adjustbox}
\end{table}

\subsection{Computation Time and Navigation Example}

Averaged over the trials and starting widths, the time required per single-view registration was 2.7--2.8~s with GK-sym and 4.7--5.0~s with SC-GK-sym; with two views, the corresponding times were 5.7 and 11.9~s. The total time required for the eight registrations of the scheme was 30--31~s per single-view trial and 70~s with two views. The corresponding times for eight runs of SC-GK-sym were 37--40~s and 94~s, and those for eight runs of GK-sym were 21~s and 44~s. The combination was thus more successful than SC-GK-sym in less time, whereas the gain over GK-sym was obtained at the cost of about 45\% (one view) to 60\% (two views) more time. For comparison, a gain of only 1.8 percentage points in mean success rate was obtained when the number of GK-sym runs was increased from four to eight. Since the registrations are independent, they can be run in parallel. The longest individual run times were about 8~s and 18~s.

In the example of Figure~\ref{fig:pipeline}, a path of 189~mm was planned on the 3D model, from 15~mm above the lower border of the 3D volume (below this level, the extracted centerline is outside the vessel) to a distal branch. In the AP projection, nine crossings with vessels more than 10~mm away in 3D were observed, with depth differences of 10--92~mm. The scheme was run with both views, and the same pose was obtained in all eight registrations. The mean deviation of the projected path was reduced from 15.2 to 0.28~mm (AP) and from 17.5 to 0.38~mm (LAT). The intended use is illustrated by this single case.

\section{Discussion}

\subsection{Geometric and Structural Constraints in Coarse Registration}

The effect of the reverse matching term was most apparent when the missing vessels were concentrated in one region. In GK-sym, the target-to-model term is included at all kernel widths. Projection contraction is limited by this term, and registration is improved at large displacements. However, the vessels visible in the image are assumed to be present in the model. When an entire region was missing, this assumption was violated, and some previously unsuccessful registrations were recovered by omitting the term at wide kernel widths. With a similar loss distributed across the vessel tree, the full extent of the image was still spanned by the remaining vessels. The smaller effect on GK-sym may be explained by this residual coverage. In SC-GK-sym, correspondences are guided by the pattern of surrounding vessels in the coarse stage. Greater tolerance of restricted model coverage and wide kernels was observed with this approach. At large displacements, however, better results could be obtained with a target-to-model term.

With a weighted target-to-model term in the coarse stage, a significant improvement was observed for SC-GK-sym alone (86.7\% to 89.3\%, $p=0.002$) but not for the combination (91.5\% to 92.0\%, $p=0.242$), and the simpler method was kept. With a low weight assigned to this term, the LAT success rate for doubled displacements was increased from 60.8\% to 74.0\% (gated) and 77.6\% (ungated). The global search experiments and details of both extensions are reported in Appendix~\ref{app:ext}.

At a starting kernel width of 32~mm, the AP success rate was approximately 31 percentage points higher with SC-GK-sym than with GK-sym. At 8~mm, no significant difference was observed. The relative performance of the two methods may therefore be misrepresented by a comparison at a single starting width. Evaluation across a range of starting widths and testing of baseline methods on ideal data are recommended.

\subsection{Complementarity and Candidate Selection}

The advantage of combining the methods was retained when the number of registrations was held constant. With a large initial displacement, better coverage of the image centerlines could be obtained by enforcing the reverse constraint throughout optimization. With a spatially restricted model, greater tolerance of missing anatomy was observed when this constraint was deferred until refinement. The average gain across conditions should be interpreted in light of these differences. For a known restriction to one region, slightly higher success rates were obtained with SC-GK-sym alone.

The small gap between candidate availability and selection success can be interpreted through Equation~(\ref{eq:relation}). After common refinement, poses from both branches are directly comparable by their final cost. In trials with no correct candidate, improvement cannot be obtained by reordering the same poses. More accurate initial alignment or a broader search may be useful in these cases.

On the same displacements, the combination was more successful in the LAT view than the published MGP results but more time was required. A run time of 0.5--0.7~s per registration on an older computer was reported by the authors of MGP \cite{mitrovic2013mgp}. In a study by Aksoy et al. \cite{aksoy2017monoplane}, a success rate above 96\% and an error of 0.40~mm were reported for single-view registration of 20 image pairs of ten patients, with initial errors of up to 100~mm and a run time below 10~s. The displacements in the present study are much smaller, so the two success rates cannot be compared directly. Optimality guarantees are available for branch-and-bound registration of cerebral vessels \cite{fu2021bnb} but are unavailable for the present methods. Other approaches are based on Lie-group formulations for robot navigation \cite{song2024ipnp}, intensity-based biplane head registration \cite{lee2025biplane}, differentiable X-ray and silhouette rendering \cite{gopalakrishnan2024diffpose,lee2025silhouette}, learning-based modeling of non-rigid coronary deformation \cite{wu2022carnet} and learned initialization for CTA--DSA registration \cite{downs2025improving}. Either of the two methods could be replaced by an alternative with a complementary failure pattern.

\subsection{Reliability of Cross-Method Agreement}

Variation across registration methods was proposed by Wu and Murphy \cite{wu2010precision} as a measure of uncertainty for CT images. In the present data, most single-view registration failures were identified by comparing two methods, whereas 25\%--39\% were missed with a second start of the same method. Neither the training images required for learned misalignment detection \cite{mitrovic2014misalignment,schaffert2020misalignment} nor the additional images required for registration networks \cite{datteri2012networks} are needed for this comparison. A second registration method is required, however, and one in five correct results is flagged.

Even at matched coverage, more failures were detected by cross-method comparison than by repeated initialization. A plausible explanation is that the same erroneous correspondences can be recovered after perturbation of the initial pose if the matching constraints are unchanged. With different coarse constraints, agreement on that solution may be less likely. This interpretation is consistent with the observed detection rates, although statistical independence of the two estimates cannot be assumed.

Agreement is an empirical indication of success, but correctness cannot be guaranteed. Errors are correlated because identical centerlines and projection geometry are used and the same cost is minimized in the fine stage. Failures can be detected when different incorrect poses are obtained after the two coarse stages and subsequent refinement. If an incorrect pose is a strong optimum of the shared cost, that pose may be obtained with both methods, as in Figure~\ref{fig:cases}d, where the distance between poses was 0.1~mm and the error was 7.2~mm. Such errors were observed mainly when only one region of the vessel tree was available, and an accepted result is less reliable in this situation. Agreement could be combined with a measure of the proportion of the visible vessel tree covered by the model. This possibility has yet to be investigated. Both methods would be affected by errors in the shared 2D segmentation or projection geometry. Such errors cannot be detected by this check.

Measuring the agreement in 3D is stricter than measuring it in the projection. The depth is poorly determined by one view and is not part of the single-view criterion, but a disagreement in depth was often accompanied by a wrong pose. The threshold is specific to the distance measure, and 2~mm in 3D should not be transferred to a distance in the projection.

\subsection{Implications for Robot-Assisted Vascular Intervention}

For path guidance, an incorrect overlay and a withheld overlay have different consequences. In the former case, an instrument path may be displayed over an unrelated vessel. In the latter, manual review or a second view may be required. Among 1073 flagged trials, 690 selected poses were correct. A flag is therefore best interpreted as a request for review. At the 2~mm threshold, acceptance was particularly low when only one region was retained, and most undetected failures were concentrated in that setting.

In the biplane example, the projected path was brought closer to its reference position in both views. The reduction in projection error was measured for a single planned path. Neither instrument tracking accuracy nor a reduction in procedural risk can be inferred from this example. For intraoperative use, the time required for registration and review would also have to be assessed under procedural conditions.

\subsection{Limitations}

The main limitation of this exploratory study is that the scheme was developed and evaluated on the same 10 patients of one center (Section~\ref{sec:dev}). Little change was observed when each patient was held out in turn and the threshold was selected on the remaining patients. An evaluation on independent data is still required. The test conditions were constructed from clinical images by simulating displacements and removing vessels from the model. The average rates are determined by the mix of test conditions, and the clinical acceptance rate will be influenced by the frequency of difficult cases. The 2D segmentation is a simple pipeline that is not suitable for non-subtracted images, for which no success rate above 30\% was obtained with any centerline method at 8~mm. Only rigid transformations were studied, the implementation was not optimized for speed, and neither the navigation error nor the benefit for the operator was measured.

\section{Conclusions}

Complementary coarse matching constraints were combined with a shared refinement objective for 3D/2D cerebral vessel registration. With eight registrations per trial, the mean success rate across 12 conditions was 91.5\% for the combination, compared with 84.5\% for GK-sym and 88.9\% for SC-GK-sym. Of all 3850 selected poses, 72.1\% were accepted by the 3D agreement check, and 99.2\% of these were correct. Overall, 94.8\% of failures were flagged. At matched acceptance rates, more failures of each individual method were detected by cross-method comparison than by repeated initialization. Of the 21 missed failures, 19 were observed with a spatially restricted model. Independent validation is needed before the agreement criterion can be used for vascular robot guidance.

\section*{Data and Code Availability}

The original contributions presented in this study are included in the article. The 3D-2D-GS-CA dataset \cite{mitrovic2013mgp} is publicly available at \url{https://lit.fe.uni-lj.si/en/research/resources/3D-2D-GS-CA/} (accessed on 30 December 2026). The source code for the registration and evaluation procedures is not publicly available. Further inquiries about the study may be directed to the corresponding author.

\section*{Use of AI Tools}

During the preparation of this work, AI-assisted tools were used solely for language polishing and coding assistance. All aspects of software architecture, algorithm design, and data validation were independently undertaken by the authors. All AI-assisted outputs were reviewed and verified by the authors, who are fully responsible for the content of this publication.

\appendix
\renewcommand{\thetable}{A\arabic{table}}\setcounter{table}{0}

\section{Additional Results}\label{app:tables}

Success rates for each starting width are listed in Table~\ref{tab:width}, individual patient results in Table~\ref{tab:patient}, and the comparison of the two agreement distances in Table~\ref{tab:distance}.

\begin{table}[!htbp]
\caption{Success rate (\%) for each starting kernel width (mm) in the 12 conditions, without selection.\label{tab:width}}
\centering\footnotesize\setlength{\tabcolsep}{4pt}
\begin{adjustbox}{max width=\textwidth}\begin{tabular}{llcccccccccccc}
\toprule
 & & \multicolumn{4}{c}{\textbf{GK-sym}} & \multicolumn{4}{c}{\textbf{Two-stage, no SC}} & \multicolumn{4}{c}{\textbf{SC-GK-sym}} \\
\cmidrule(lr){3-6}\cmidrule(lr){7-10}\cmidrule(lr){11-14}
\textbf{Condition} & \textbf{View} & 8 & 16 & 32 & 64 & 8 & 16 & 32 & 64 & 8 & 16 & 32 & 64 \\
\midrule
Original displacements & AP & 92.0 & 78.5 & 65.0 & 40.0 & 91.3 & 90.0 & 85.3 & 82.0 & 93.8 & 96.0 & 94.0 & 89.8 \\
 & LAT & 85.5 & 65.3 & 57.5 & 49.8 & 79.5 & 77.5 & 54.8 & 47.8 & 83.8 & 82.0 & 70.8 & 60.8 \\
 & biplane & 100.0 & 100.0 & 100.0 & 100.0 & 99.0 & 100.0 & 100.0 & 100.0 & 99.5 & 100.0 & 100.0 & 100.0 \\
Doubled displacements & AP & 80.0 & 72.8 & 60.8 & 40.2 & 66.6 & 72.4 & 69.4 & 65.6 & 67.8 & 77.8 & 80.8 & 80.6 \\
 & LAT & 65.8 & 57.4 & 55.8 & 49.6 & 49.0 & 46.8 & 37.4 & 33.0 & 52.0 & 52.2 & 46.2 & 42.2 \\
 & biplane & 95.2 & 98.8 & 99.2 & 97.6 & 84.8 & 88.4 & 93.6 & 97.2 & 86.0 & 91.6 & 97.2 & 99.2 \\
3D threshold raised (0.2\% of voxels) & AP & 92.0 & 88.5 & 79.0 & 60.0 & 91.0 & 91.5 & 91.5 & 91.5 & 93.5 & 97.0 & 97.0 & 97.5 \\
 & LAT & 93.5 & 82.0 & 64.0 & 24.5 & 79.5 & 79.5 & 77.0 & 79.0 & 87.0 & 93.0 & 94.5 & 91.5 \\
3D threshold raised (0.1\% of voxels) & AP & 74.5 & 43.5 & 21.5 & 22.0 & 72.5 & 74.5 & 76.5 & 77.0 & 80.5 & 87.5 & 85.5 & 78.0 \\
 & LAT & 84.0 & 70.5 & 58.5 & 47.0 & 68.0 & 67.5 & 61.5 & 63.0 & 75.0 & 85.5 & 88.0 & 91.0 \\
50\% of the model (one region) & AP & 33.3 & 15.8 & 9.8 & 6.0 & 53.8 & 54.3 & 55.3 & 54.3 & 61.3 & 63.3 & 62.0 & 59.3 \\
 & LAT & 40.0 & 9.3 & 3.0 & 1.3 & 50.3 & 42.8 & 38.5 & 35.5 & 55.0 & 50.0 & 44.5 & 40.3 \\
\midrule
\textbf{Mean} & & 78.0 & 65.2 & 56.2 & 44.8 & 73.8 & 73.8 & 70.1 & 68.8 & 77.9 & 81.3 & 80.0 & 77.5 \\
\bottomrule
\end{tabular}
\end{adjustbox}
\end{table}

\begin{table}[!htbp]
\caption{Results of the individual patients. Success rates are means over the 12 conditions; the decisions are based on the 385 trials of each patient (threshold 2~mm).\label{tab:patient}}
\centering\footnotesize
\begin{adjustbox}{max width=\textwidth}\begin{tabular}{ccccccc}
\toprule
\textbf{Dataset} & \multicolumn{3}{c}{\textbf{Mean success rate, eight runs (\%)}} & \textbf{Accepted} & \textbf{Correct among} & \textbf{Failures} \\
 & \textbf{GK-sym} & \textbf{SC-GK-sym} & \textbf{Both} & \textbf{(\%)} & \textbf{accepted (\%)} & \textbf{flagged} \\
\midrule
1 & 79.3 & 90.5 & 90.3 & 71.4 & 98.9 & 39/42 \\
2 & 88.1 & 89.3 & 93.8 & 77.7 & 99.7 & 24/25 \\
3 & 94.2 & 96.6 & 98.3 & 87.8 & 100.0 & 8/8 \\
4 & 78.0 & 85.1 & 90.0 & 63.1 & 98.8 & 39/42 \\
5 & 84.0 & 90.5 & 90.7 & 71.9 & 100.0 & 47/47 \\
6 & 85.4 & 80.6 & 87.7 & 65.7 & 99.6 & 62/63 \\
7 & 82.3 & 88.1 & 88.9 & 66.2 & 97.3 & 46/53 \\
8 & 84.5 & 90.8 & 93.8 & 72.7 & 99.6 & 31/32 \\
9 & 84.5 & 89.7 & 93.5 & 70.6 & 98.9 & 29/32 \\
10 & 84.4 & 87.9 & 88.5 & 74.0 & 99.3 & 58/60 \\
\bottomrule
\end{tabular}
\end{adjustbox}
\end{table}

\begin{table}[!htbp]
\caption{Agreement measured in 3D and in the projection (3400 single-view trials). Chosen thresholds: largest value up to 5~mm with at least 99\% correct acceptances on nine datasets, applied to the tenth.\label{tab:distance}}
\centering\footnotesize
\begin{adjustbox}{max width=\textwidth}\begin{tabular}{llccc}
\toprule
\textbf{Distance} & \textbf{Threshold (mm)} & \textbf{Accepted (\%)} & \textbf{Correct among accepted (\%)} & \textbf{Failures flagged (\%)} \\
\midrule
3D, $D$ & 2.0 & 68.6 & 99.1 & 94.8 \\
 & 1.6--4.3 (chosen) & 69.6 & 99.0 & 94.1 \\
projected, $D_{\mathrm{proj}}$ & 2.0 & 71.9 & 97.6 & 85.4 \\
 & 0.3--0.6 (chosen) & 70.1 & 99.0 & 94.1 \\
\bottomrule
\end{tabular}
\end{adjustbox}
\end{table}

\section{Extensions of the Method}\label{app:ext}

In the first extension, a target-to-model term was added to the coarse stage of SC-GK-sym, in which each 2D point is weighted by its shape-context similarity to the model (gated term). Its weight (0.25) was chosen among 0.25, 0.5 and 1 in 40,000 registrations to simulated 2D centerlines, and the method was then run once on the 12 conditions, together with an ungated version of the same weight. The simulated centerlines were gold-standard projections of the model with 0.5~mm of random noise, 20\% of the points removed in blocks and 50\% clutter curves added.

\begin{table}[!htbp]
\caption{Success rate (\%) with doubled displacements after a global search (width 8~mm, $n=500$).\label{tab:init}}
\centering\footnotesize
\begin{adjustbox}{max width=\textwidth}\begin{tabular}{lcccccc}
\toprule
 & \multicolumn{3}{c}{\textbf{GK-sym}} & \multicolumn{3}{c}{\textbf{SC-GK-sym}} \\
\cmidrule(lr){2-4}\cmidrule(lr){5-7}
\textbf{Global search} & AP & LAT & Biplane & AP & LAT & Biplane \\
\midrule
None & 80.0 & 65.8 & 96.6 & 67.8 & 52.0 & 85.4 \\
Random search & 91.6 & 83.4 & 99.6 & 89.0 & 81.6 & 98.4 \\
GWO & 94.4 & 86.8 & 100.0 & 94.8 & 85.6 & 99.6 \\
PSO & 95.6 & 84.8 & 100.0 & 97.2 & 83.6 & 100.0 \\
\bottomrule
\end{tabular}
\end{adjustbox}
\end{table}

With the gated target-to-model term added to the coarse stage, the success rate of SC-GK-sym after width selection was increased from 86.7\% to 89.3\% (10/0 datasets, $p=0.002$), mainly with doubled displacements in the LAT view (60.8\% to 74.0\%). With the same weight assigned to the ungated term, the success rate was 89.6\% ($p=0.322$ against the gated term), so no benefit of the gate was found after width selection; a benefit was observed only at a fixed wide kernel (mean 81.5\% vs. 74.0\% at 64~mm). In the combination, the mean success rate was increased with the gated variant from 91.5\% to 92.0\% ($p=0.242$), and the simpler method was kept.

In the second extension, a global search was performed before registration over $\pm24^\circ$ and $\pm44$~mm by random search, particle swarm optimization (PSO) \cite{kennedy1995pso} or the grey wolf optimizer (GWO) \cite{mirjalili2014gwo} with 2400 evaluations of the score of Equation~(\ref{eq:score}) with $\sigma_F=10$~mm (doubled displacements, 50 per dataset, starting width 8~mm). The registration was started from the best pose found and from the initial pose, and the result with the higher $F$ was kept. After global search, the single-view success rates of both methods were increased by 12--34 percentage points (Table~\ref{tab:init}). No significant difference was found between PSO and GWO. PSO was better than random search for SC-GK-sym in the AP view (97.2\% vs. 89.0\%, $p=0.004$) but not in the LAT view (83.6\% vs. 81.6\%, $p=0.820$). After PSO, no significant difference was found between the two registration methods ($p\geq0.250$).

\end{document}